\documentclass[Afour,sagev,times]{sagej}

\usepackage{moreverb,url}

\usepackage[colorlinks,bookmarksopen,bookmarksnumbered,citecolor=red,urlcolor=red]{hyperref}

\newcommand\BibTeX{{\rmfamily B\kern-.05em \textsc{i\kern-.025em b}\kern-.08em
T\kern-.1667em\lower.7ex\hbox{E}\kern-.125emX}}

\def\volumeyear{2025}

\usepackage{svg}
\usepackage{algorithm}
\usepackage{algpseudocode}
\usepackage{subcaption}

\usepackage{tikz}
\usetikzlibrary{shapes.geometric, arrows.meta, positioning, fit, calc, decorations.pathreplacing}

\graphicspath{{pics/}}

\usepackage{xcolor}

\newcommand{\blue}[1]{\textcolor{blue}{#1}}

\begin{document}

\runninghead{Daoud et al. AWBF}

\title{
\textcolor{blue}{An Adaptive Multi-Agent Framework for  Decentralized Bounding-Box Fusion in Object Detection}
}

\author{Alaa DAOUD\affilnum{1}, Hiba ALQASIR\affilnum{1}, Corentin BUNEL\affilnum{2}, and Maxime GUERIAU\affilnum{3}}

\affiliation{\affilnum{1} Université Polytechnique Hauts-de-France, INSA Hauts-de-France, CNRS, UMR 8201-LAMIH, 59313, Valenciennes, France\\
\affilnum{2} CEREMA, ENDSUM, Le Grand-Quevilly, France\\
\affilnum{3} INSA Rouen Normandie, Univ Rouen Normandie, Univ Le Havre Normandie, Normandie Univ, LITIS UR 4108, F-76000 Rouen, France}

\corrauth{Alaa DAOUD, Université Polytechnique Hauts-de-France, CNRS, UMR 8201-LAMIH, 59313, Valenciennes, France}

\email{alaa.daoud@uphf.fr}

\begin{abstract}
Object detection is a fundamental task in computer vision, with applications in autonomous driving, surveillance, and other perception-based systems.
Object detectors generate numerous bounding box proposals, necessitating filtering techniques to optimize classical metrics such as precision and recall. Traditional methods utilize Non-Maximum Suppression (NMS) to filter out the less accurate proposals, while others such as Weighted Boxes Fusion (WBF), employ static confidence-weighted averaging to fuse bounding boxes of certain similarity.

\textcolor{blue}{This work introduces an adaptive multi-agent framework for bounding-box fusion that reformulates the fusion process as a decentralized coordination problem. Within the proposed framework, each bounding box is represented by an autonomous agent that interacts with neighbouring agents through configurable coordination mechanisms. The framework supports multiple interaction models, including decentralized weighted fusion, auction-based competition, adaptive multi-round negotiation, and incremental fusion, providing a unified environment for investigating different coordination behaviours.
\\
The framework is evaluated on the COCO validation benchmark using twenty-one heterogeneous object detector outputs and the standard COCO evaluation protocol.
Experimental results show that the decentralized implementation reproduces the performance of the original WBF algorithm while enabling alternative coordination strategies with different precision--recall and computational trade-offs. Additional experiments analyse the influence of cooperation, negotiation parameters, execution time, and statistical stability through bootstrap evaluation.
This work demonstrates the feasibility of applying Multi-Agent Systems to bounding-box fusion and provides a modular, reproducible experimental framework for studying decentralized coordination mechanisms in object detection.}

\vspace{0.5cm}

\emph{ This work extends our paper presented at the 13th International Workshop on Agents in Traffic and Transportation (ATT 2024) held in conjunction with ECAI 2024~\cite{daoud2024introducing}.}
\end{abstract}

\keywords{Perception Systems, 
Computer Vision, 
Object Detection,
Bounding Boxes, Adaptive Fusion,
Multi-agent Systems, 
Cooperation, Competition, Negotiation}

\maketitle
\begin{figure}
    \centering
    \includegraphics[width=\columnwidth]{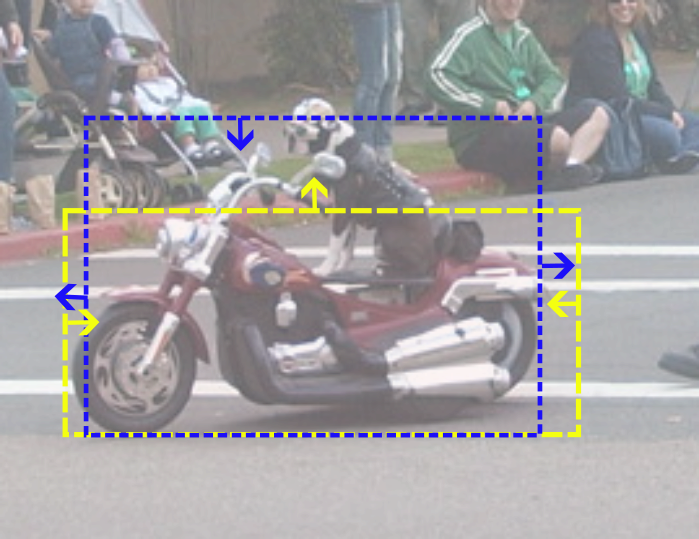}
    \caption{Adaptive fusion of 2 bounding boxes for motorcycle, image \#495357 from COCO dataset (cropped)}
    \label{fig:my_label}
\end{figure}
\section{Introduction}

Modern perception systems, rely on object detection to identify and localize objects within images. This capability is fundamental to numerous applications, including autonomous driving, intelligent transportation systems, robotics, and surveillance. In autonomous vehicles and intelligent transportation systems (ITS) in particular, accurate object detection enables the identification of surrounding road users and obstacles, supporting scene understanding and safe decision-making~\cite{RCNN}.
Object detectors typically produce multiple overlapping bounding-box predictions for the same object. These redundant detections must be filtered or fused before generating the final detection results. Classical post-processing methods such as Non-Maximum Suppression (NMS) eliminate redundant detections by retaining only the highest-confidence prediction, whereas Weighted Boxes Fusion (WBF) combines overlapping detections using confidence-weighted averaging to improve localization accuracy~\cite{solovyev2021weighted}. Owing to its strong empirical performance, WBF has become one of the reference methods for bounding-box fusion.
Despite their effectiveness, existing fusion algorithms remain inherently centralized. They assume that all detections are simultaneously available to a single decision-making process responsible for clustering, weighting, and fusion. While this formulation is well suited to conventional computer vision pipelines, it provides little support for investigating decentralized coordination strategies, distributed execution, or adaptive interactions between individual detections. \blue{Consequently, it remains unclear whether the bounding-box fusion process can be reformulated as a decentralized coordination problem while preserving the effectiveness of established fusion algorithms.}


{At the same time, Multi-Agent Systems (MAS) have become an established paradigm for modelling decentralized decision making in domains such as intelligent transportation systems, robotics, distributed optimization and autonomous resource allocation~\cite{Weiss1998A,vinyals2019alphastar,yang2023real}. By representing individual entities as autonomous agents that interact through cooperation, competition or negotiation, MAS offer a flexible computational framework capable of adapting its behaviour according to the characteristics of the problem while naturally supporting distributed implementations. With the multi-agent paradigm, we can build problem models that are largely independent of specific solution algorithms, enabling flexible specification of agent behaviors and coordination mechanisms to align with different solution methods~\cite{daoud2021generic}.}
MAS can adjust their strategies according to different scenarios~\cite{Liang2022Dynamic,Shen2020Neural}, for example, by adapting bounding box fusion parameters based on context, scene complexity, or environmental changes~\cite{Wang2019Multi_View}. By operating independently on different hardware, they optimize computing power and allow for increased scalability~\cite{Azevedo2017Multiagent}. Local decisions can then be combined through a global process to improve result accuracy~\cite{Zhong2021Behavior}.

Despite these advantages, the application of Multi-Agent Systems to low-level computer vision tasks such as bounding-box fusion remains largely unexplored. Existing research has focused primarily on improving fusion rules themselves, while little attention has been devoted to reformulating the fusion process as a decentralized coordination problem. \textcolor{blue}{Consequently, it remains an open research question whether bounding-box fusion can be represented as a society of autonomous agents without sacrificing the behaviour and performance of established fusion algorithms.}

\textcolor{blue}{This work addresses this question by introducing an adaptive multi-agent framework for bounding-box fusion. Rather than proposing a direct replacement for existing fusion algorithms, the objective is to investigate the feasibility of applying Multi-Agent Systems to this computer vision task by representing each bounding box as an autonomous agent capable of interacting with neighbouring agents through configurable coordination mechanisms. Within the proposed framework, different behaviours—including cooperative weighted fusion, competition, auction-inspired coordination, adaptive multi-round negotiation and incremental execution—can be implemented while sharing the same underlying architecture and communication model.}

As  MAS can continuously learn from their environment and from interactions between agents~\cite{Niemi2012Improving}, they pave the way for adaptive systems. This capability motivates the ``agentification" approach, which aims to 
further enhance adaptability and performance in evolving 
scenarios. Agent-based approaches are particularly well-suited for integrating diverse models and data sources~\cite{Korus2017Multi_Scale}, a critical aspect of ensemble methods like WBF, where predictions from different models are combined.

Agentification of methods such as NMS or WBF involves assigning an agent to each bounding box, enabling dynamic adjustments based on the characteristics of the boxes. This approach addresses real-time processing challenges while improving scalability through decentralized decision-making~\cite{stone2000multiagent,fault-tolerant,lujak2020scalable}.
Our previous work introduced a proof of concept demonstrating that Weighted Boxes Fusion (WBF) could be reformulated as a decentralized process through autonomous agent interactions and that competitive behaviours could be incorporated into the fusion process~\cite{daoud2024introducing}. Building upon this initial study, the present work extends the proof of concept into a complete experimental framework for multi-agent bounding-box fusion. 

\color{blue} Besides introducing additional coordination mechanisms, the proposed framework is evaluated using a reconstructed version of the original WBF benchmark on the complete COCO validation dataset and is accompanied by a reproducible evaluation pipeline, statistical analysis, and computational performance assessment.
The main contributions of this work are summarized as follows:

\begin{itemize}

\item We introduce an adaptive multi-agent framework for bounding-box fusion that reformulates the fusion process as a decentralized coordination problem, where each bounding box is represented as an autonomous agent.

\item Within this framework, we implement and investigate multiple coordination strategies, including decentralized weighted fusion reproducing the behaviour of WBF, auction-based competition, adaptive multi-round negotiation, and an incremental execution model, providing a unified environment for studying different interaction behaviours.

\item We reconstruct the original WBF benchmark and develop a reproducible experimental pipeline supporting automatic benchmark reconstruction, prediction validation, coordinate normalization, runtime profiling, and bootstrap-based statistical evaluation.

\item We conduct an extensive experimental study on the complete COCO validation benchmark, including benchmark reproduction, mechanism-level analyses, computational performance evaluation, and statistical stability assessment, demonstrating the feasibility of applying Multi-Agent Systems to bounding-box fusion while preserving the performance of established centralized methods.

\end{itemize}

\color{black}

\section{Related Work}

Object detection systems frequently produce multiple overlapping detections for the same object, making post-processing an essential step of modern perception pipelines. Bounding-box fusion techniques aim to combine redundant detections into more accurate object representations, while Multi-Agent Systems (MAS) provide computational models for decentralized coordination among autonomous entities. This section reviews the main developments in both areas and highlights the research gap addressed by the proposed framework.

\subsection{Fusion Techniques in Object Detection}
Bounding-box fusion methods improve detection quality by reducing duplicate detections and refining object localization. Existing approaches can be broadly categorized into suppression-based methods, confidence-aware fusion strategies, end-to-end detection frameworks, multi-model fusion algorithms, and multi-sensor fusion techniques.


\begin{itemize}

    \item \textbf{Advanced Fusion Strategies in Single Models.}
    Traditional object detection models generate multiple bounding boxes for detected objects, typically filtered using Non-Maximum Suppression (NMS)~\cite{neubeck2006efficient} to eliminate lower-confidence predictions. 
    
    Greedy selection methods like SoftNMS~\cite{bodla2017soft}, FitnessNMS~\cite{tychsen2018improving} and SofterNMS~\cite{he2018softer} have been proposed to reduce the risk of incorrectly discarding valuable detections while improving localization accuracy, either by dynamically adjusting suppression thresholds or by incorporating spatial and confidence-based criteria. However, more advanced fusion strategies have been developed to refine this process.
    
    Tan et al.~(2019) introduced Learn2Rank~\cite{tan2019learning}, a learning-based ranking approach that dynamically optimizes bounding box selection rather than relying on predefined  Intersection over Union (IoU) thresholds. 
    
    Zheng et al.~(2020) proposed Distance-IoU Non-Maximum Suppression (DIoU-NMS)~\cite{zheng2020distance}, which considers the spatial distance between bounding box center points. This results in improved localization, especially for objects with varying scales and aspect ratios.

    Qian et al.~(2020) proposed an object detection method for remote sensing images that enhances performance through multi-level feature fusion. Their approach integrates a fusion module into hierarchical deep networks, leveraging features from multiple levels to improve the precision of object localization~\cite{qian2020bounding}. \blue{
    Similarly, Khan et al.~(2022) proposed a unified deep learning framework that exploits multi-scale feature representations to improve object detection in high-resolution satellite imagery~\cite{khan2022unified}.
    }

    \item \textbf{End-to-End Learning Frameworks.}
    Recent advancements in object detection models have incorporated end-to-end learning, eliminating the need for post-processing steps like NMS. CenterNet~\cite{duan2019centernet} directly predicts object locations using a triplet keypoint-based approach, while DETR (Detection Transformer)~\cite{carion2020end} employs a transformer-based architecture to enhance detection accuracy. POTO (Prediction-aware One-to-One Assignment)~\cite{wang2021end}  further refines object detection by optimizing box selection and matching strategies.    

    \item \textbf{Multi-Model Bounding Box Fusion.}
    Instead of discarding lower-confidence predictions, some approaches merge independently detected bounding boxes from different models, leveraging their complementary strengths. 
    
    Among confidence-based fusion algorithms, Weighted Boxes Fusion (WBF)~\cite{solovyev2021weighted} has become one of the reference methods for combining predictions from multiple object detectors. Rather than suppressing redundant detections, WBF computes a confidence-weighted average of overlapping bounding boxes, consistently improving localization accuracy while preserving complementary information from different detectors.

   
    \item \textbf{Multi-Sensor Data Fusion.}
    Incorporating data from multiple sensor modalities further improves detection accuracy. Fusing 2D image data with 3D point cloud information from LiDAR sensors provides richer spatial context, leading to better recall rates and more precise object localization.

    Arnold et al.~(2020) introduced two fusion schemes: early fusion, which combines point clouds from multiple spatially diverse sensors before detection, and late fusion, which merges independently detected bounding boxes. The results demonstrated that early fusion significantly outperforms late fusion in detection accuracy, albeit at the cost of higher communication bandwidth~\cite{arnold2020cooperative}.

    Roy et al.~(2022) explored deep learning frameworks integrating multiple modalities such as image, radar, acoustic, and seismic data. Their work highlights the potential of exploiting complementary latent embeddings to improve vehicle detection and tracking precision in autonomous driving systems~\cite{roy2022multi}.

\end{itemize}

\blue{Although these approaches have significantly improved detection accuracy, they all rely on centralized decision-making during the fusion process. To the best of our knowledge, existing bounding-box fusion algorithms do not provide a general framework for investigating decentralized coordination among individual detections, motivating the multi-agent formulation proposed in this work.}


\subsection{Multi-Agent Coordination and Auction-Based Negotiation}

Multi-Agent Systems (MAS) provide a computational framework for solving decentralized coordination problems through interactions among autonomous agents. Coordination mechanisms such as auctions and negotiation protocols have been successfully applied to distributed resource allocation, robotic teams, and sensor networks, making them attractive candidates for decentralized decision-making. Auction-based mechanisms enable autonomous agents to coordinate decisions by submitting bids according to predefined utility functions. Common auction models include first-price sealed-bid auctions~\cite{bichler2015coordination}, second-price (Vickrey) auctions~\cite{vickrey1961counterspeculation}, and combinatorial auctions~\cite{bhat2019multiarmed}, each offering different trade-offs between computational complexity, incentive compatibility, and global optimization. Negotiation-based approaches extend these mechanisms by allowing agents to iteratively revise proposals before reaching an agreement, and have been successfully applied to multi-agent task allocation, multi-robot planning, and distributed path coordination~\cite{cao2016multi}.

Multi-agent coordination in auction-based and negotiation-based systems can be categorized based on interaction topology (one-to-one, one-to-many, many-to-many) and whether the process is centralized or decentralized.
A centralized approach relies on a single controller that oversees all agent interactions, optimizing efficiency but limiting adaptability~\cite{dahlquist2024bidding}. In contrast, decentralized coordination allows agents to negotiate and bid independently, offering greater flexibility in decision-making at the cost of increased computational overhead~\cite{geft2023multiagent}.

In one-to-one coordination, interactions occur between two agents at a time, often in the form of first-price sealed-bid auctions where the highest bidder wins and pays their bid. In  a previous work within the domain of resource allocation, we proposed a decentralized auction-based approach where each auction round involves only two agents competing, ensuring efficient distributed decision-making~\cite{daoud2020decentralized, daoud2021ornina}. This design avoids the need for a central auctioneer and allows for progressive resolution of conflicts through the auto-determination of winner as agents considered trustworthy.

In one-to-many coordination, a single agent interacts with multiple bidders, commonly seen in reverse auctions where multiple competitors submit bids, and a requester selects the most suitable response. Najjar and Picard (2017) introduced a negotiation-based one-to-many framework in which a centralized agent dynamically adjusts offers across multiple bidders to optimize collective satisfaction. Unlike our first-price one-to-one auctions, this approach incorporates multi-round adaptive negotiation, allowing agents to refine bids over time~\cite{najjar2017adaptive}.

In many-to-many coordination, multiple agents interact in a competitive or cooperative setting, often seen in combinatorial auctions or negotiation-based coalitions. These systems rely on decentralized mechanisms where bids, adjustments, and decisions are made dynamically without a single coordinator~\cite{bhat2019multiarmed}. Negotiation-based many-to-many systems use adaptive bidding and conflict resolution to optimize global efficiency in multi-agent decision-making~\cite{cao2016multi, kong2019negotiation}.

These coordination paradigms provide the foundation for the interaction mechanisms investigated in the proposed multi-agent framework. To the best of our knowledge, these methods have not been explored in the context of bounding box fusion, presenting a promising avenue for future research in multi-agent object detection.

\subsection{Multi-Agent Systems for Object Detection and Perception}
The integration of Multi-Agent Systems (MAS) into object detection and perception has been explored in various applications, leveraging distributed intelligence to improve recognition, tracking, and decision-making. Several studies highlight the advantages of MAS in enhancing detection accuracy, optimizing task allocation, and facilitating real-time collaboration.

\begin{itemize}
    \item \textbf{MAS for Object Recognition and Tracking.}
    Early work by Choksuriwong et al.~(2005) introduced a MAS for image understanding, using a distributed system on a cluster computer to localize and recognize objects. This approach leveraged invariant features and supervised classification, demonstrating its relevance for traffic monitoring applications~\cite{choksuriwong2005mas}. Mahmoudi et al.~(2013) further advanced this concept by applying MAS to object recognition in urban environments, utilizing WorldView-2 satellite imagery and digital surface models to improve detection accuracy~\cite{mahmoudi2013mas}.

    Fekir et al.~(2015) introduced a MAS framework for boundary detection and object tracking, employing active contours and multi-resolution processing. This approach significantly enhanced vehicle and pedestrian tracking accuracy, making it well-suited for ITS~\cite{fekir2015mas}. Jiang et al.~(2019) proposed a multi-agent deep reinforcement learning (MADRL) method for multi-object tracking, integrating YOLO~\cite{redmon2016yolo} V3 for object detection with Independent Q-Learners (IQL) for policy learning. This method improved precision, accuracy, and robustness, which is particularly beneficial for real-time traffic monitoring and surveillance~\cite{jiang2019madrl}.

    \item \textbf{MAS for Collaborative Perception.}
    MAS offers a unique advantage in object detection by enabling agents to collaborate, exchange information, and jointly refine detection results. Unlike standalone detection methods, MAS can leverage multiple sensors or vehicles as independent agents, providing diverse perspectives that enhance detection reliability. 
    
    Vincent et al.~(2022) developed a stereovision-based MAS that enables agents to enhance scene understanding through graph matching, addressing challenges in correspondence identification and occlusion~\cite{vincent2022mas}. Similarly, Coelho et al.~(2023)  proposed a multi-agent system for multimodal machine learning on edge devices, where agents process different data modalities to improve object detection reliability~\cite{coelho2023multi}.
    
    Wang et al.~(2023) proposed a collaborative approach utilizing multi-agent deep Q-networks and multi-scale feature representation to enhance object detection in medical image analysis. Their method eliminates reliance on numerous candidate bounding boxes, improving localization precision while reducing redundant computations. This approach extends beyond ITS, optimizing real-time detection through reinforcement learning-based agent collaboration~\cite{wang2023enhancing}. Meanwhile, Dao et al.~(2024) explored V2X communication as a means to enhance multi-vehicle perception by enabling real-time exchange of detection outputs among agents. Their approach balances bandwidth efficiency with detection performance, reducing the need for extensive modifications to individual vehicle models. By facilitating cooperative perception, this method improves localization accuracy at intersections and in occlusion-prone environments, addressing a key challenge in autonomous driving~\cite{dao2024practical}.

    \item \textbf{MAS for Bounding Box Fusion.}
    Despite significant advancements in standalone machine learning models, the potential of MAS in object detection and bounding box fusion remains an area of ongoing research. Coordination strategies allow autonomous agents to negotiate detection outputs, refining bounding box placement based on confidence scores and spatial agreements. By iteratively adjusting detection proposals through collaboration, MAS can achieve precise and consistent object localization.

    While the application of MAS in bounding box fusion is still an emerging area, some studies have begun to explore this integration. Xu et al.~(2022) proposed a model-agnostic multi-agent perception framework that addresses confidence score discrepancies among heterogeneous agents, enhancing the aggregation of bounding boxes across different models ~\cite{xu2023model}.


\end{itemize}

Auction-based and negotiation-based coordination mechanisms have been applied to perception tasks, facilitating dynamic task distribution and adaptive decision-making. In autonomous vehicles, these strategies improve path planning and obstacle avoidance, while in multi-robot systems, they enhance flexibility in navigating complex environments. 

Despite their potential, these coordination strategies remain underexplored in the context of low level tasks in object detection such as bounding box fusion, 
\blue{leaving open the question of whether bounding-box fusion can be reformulated as a decentralized coordination problem without sacrificing detection performance. 
}

\subsection{Scope of this work}

Existing studies demonstrate the effectiveness of centralized fusion algorithms and the versatility of multi-agent coordination in distributed decision-making. However, to the best of our knowledge, no previous work has proposed a general multi-agent framework for reformulating bounding-box fusion as a decentralized coordination problem. The framework presented in this paper addresses this gap by providing a unified environment for investigating cooperative, competitive, negotiation-based, and incremental coordination mechanisms while preserving compatibility with established fusion algorithms such as WBF.

\section{Methodology}
This section describes the methodology employed to develop a robust multi-agent framework for bounding-box fusion. Rather than treating fusion as a centralized optimization problem, the proposed framework represents each bounding box as an autonomous software agent capable of interacting with neighbouring agents through configurable coordination mechanisms. This formulation provides a unified environment in which different coordination strategies—including cooperative fusion, auction-based competition, and adaptive negotiation—can be implemented while sharing the same communication model and evaluation pipeline.


\begin{figure*}[t]
\centering
\resizebox{\textwidth}{!}{
\begin{tikzpicture}[
    >=Latex,
    font=\small,
    node distance=7mm and 9mm,
    block/.style={
        rectangle,
        rounded corners=3pt,
        draw=black!70,
        thick,
        align=center,
        fill=white,
        minimum height=1.05cm
    },
    input/.style={
        block,
        text width=2.35cm,
        minimum height=2.35cm
    },
    central/.style={
        block,
        fill=gray!12,
        text width=2.9cm,
        minimum height=1.8cm
    },
    mas/.style={
        block,
        fill=blue!6,
        draw=blue!55,
        text width=2.45cm,
        minimum height=1.8cm
    },
    mech/.style={
        block,
        text width=2.05cm,
        minimum height=2.05cm
    },
    coop/.style={mech, fill=green!12, draw=green!50!black},
    comp/.style={mech, fill=orange!15, draw=orange!70!black},
    nego/.style={mech, fill=purple!10, draw=purple!60!black},
    optional/.style={
        block,
        fill=orange!10,
        draw=orange!70!black,
        text width=6.8cm,
        minimum height=0.9cm
    },
    eval/.style={
        block,
        fill=green!10,
        draw=green!50!black,
        text width=2.8cm,
        minimum height=4.4cm
    },
    framegray/.style={
        rectangle,
        rounded corners=6pt,
        draw=black!45,
        dashed,
        thick
    },
    frameblue/.style={
        rectangle,
        rounded corners=6pt,
        draw=blue!60,
        dashed,
        thick
    },
    arrow/.style={->, thick},
    optarrow/.style={->, thick, dashed, black!70}
]


\node[input] (models) at (0,0)
{\textbf{Object Detection}\\
\textbf{Models}\\[1mm]
{\footnotesize Multiple detectors}};

\node[input, right=of models] (candidates)
{\textbf{Candidate}\\
\textbf{Bounding Boxes}\\
\textbf{+ Scores}};

\draw[arrow] (models) -- (candidates);

\coordinate (split) at ($(candidates.east)+(0.55,0)$);
\draw[arrow] (candidates.east) -- (split);


\node[central] (c1) at ($(split)+(5.4,3.0)$)
{\textbf{Centralized}\\
\textbf{Fusion}\\[1mm]
{\footnotesize WBF\cite{solovyev2021weighted} / NMS\cite{neubeck2006efficient} / Soft-NMS\cite{bodla2017soft} }};

\node[central, right=of c1] (c2)
{\textbf{Global}\\
\textbf{Decision}\\[1mm]
{\footnotesize all detections processed together}};

\node[central, right=of c2] (c3)
{\textbf{Final}\\
\textbf{Detections}\\
{\footnotesize baseline output}};

\node[font=\bfseries, anchor=south] (ctitle)
at ($(c1.north)!0.5!(c3.north)+(0,0.65)$)
{Existing Centralized Methods (Baseline)};

\node[font=\itshape\footnotesize, anchor=south] (csubtitle)
at ($(ctitle.south)+(0,-0.45)$)
{centralized processing of all detections};

\node[framegray, fit=(c1)(c2)(c3)(ctitle)(csubtitle), inner sep=5mm] (cframe) {};

\draw[arrow] (split) |- (c1.west);
\draw[arrow] (c1) -- (c2);
\draw[arrow] (c2) -- (c3);


\node[mas] (m1) at ($(split)+(2.0,-2.0)$)
{\textbf{Agentification}\\[1mm]
{\footnotesize one bounding box\\= one agent}};

\node[mas, right=of m1] (m2)
{\textbf{Shared}\\
\textbf{Blackboard}\\[1mm]
{\footnotesize local neighbourhoods\\and exchanged information}};

\node[block, fill=blue!4, draw=blue!55, text width=8.9cm,
      minimum height=3.9cm, right=of m2] (coordbox) {};

\node[font=\bfseries, text=blue!70!black]
at ($(coordbox.north)+(0,-0.35)$)
{Coordination Mechanisms};

\node[font=\footnotesize]
at ($(coordbox.north)+(0,-0.73)$)
{interchangeable agent behaviours};

\node[coop] (coop) at ($(coordbox.center)+(-2.95,-0.3)$)
{\textbf{Cooperative}\\
\textbf{Fusion}\\
{\footnotesize AWBF}\\[1mm]
{\footnotesize decentralized\\weighted fusion}};

\node[comp] (comp) at ($(coordbox.center)+(0,-.3)$)
{\textbf{Competition}\\
{\footnotesize auction-based}\\[1mm]
{\footnotesize attack--defense\\selection}};

\node[nego] (nego) at ($(coordbox.center)+(2.95,-.3)$)
{\textbf{Negotiation}\\
{\footnotesize multi-round}\\[1mm]
{\footnotesize adaptive\\refinement}};

\node[optional, below=0.45cm of coordbox, text width=4.9cm] (inc)
{\textbf{Optional Incremental Execution}
\quad {\footnotesize progressive update of the fusion state}};

\node[mas, right=of coordbox] (mout)
{\textbf{Final}\\
\textbf{Detections}\\
{\footnotesize MAS output}};

\node[font=\bfseries\large, text=blue!70!black, anchor=south] (mtitle)
at ($(m1.north)!0.5!(mout.north)+(0,1.5)$)
{Proposed Multi-Agent Framework};

\node[font=\itshape\footnotesize, text=blue!70!black, anchor=south] (msubtitle)
at ($(mtitle.south)+(0,-0.45)$)
{decentralized coordination among autonomous agents};

\node[frameblue, fit=(m1)(m2)(coordbox)(inc)(mout)(mtitle)(msubtitle),
      inner sep=5mm] (mframe) {};

\draw[arrow] (split) |- (m1.west);
\draw[arrow] (m1) -- (m2);
\draw[arrow] (m2) -- (coordbox.west);
\draw[arrow] (coordbox.east) -- (mout.west);

\draw[optarrow] (coop.south) -- ++(0,-0.25) |- (inc.west);
\draw[optarrow] (comp.south) -- (inc.north);
\draw[optarrow] (nego.south) -- ++(0,-0.25) |- (inc.east);


\node[eval] (eval) at ($(mout.east)+(3.3,2.0)$)
{\textbf{Evaluation}\\
\textbf{\& Analysis}\\[2mm]
\begin{minipage}{2.5cm}
\footnotesize
$\bullet$ COCO AP / AR\\[1mm]
$\bullet$ Runtime analysis\\[1mm]
$\bullet$ Profiling\\[1mm]
$\bullet$ Validation checks\\[1mm]
$\bullet$ Reproducibility
\end{minipage}};

\coordinate (merge) at ($(mout.east)+(1.0,0)$);
\coordinate (merge2) at ($(merge)+(0,5)$);
\draw[arrow] (c3.east) -- (merge2) |- (eval.west);
\draw[arrow] (mout.east) -- (merge) |- (eval.west);



\end{tikzpicture}
}
\caption{
\blue{
Overview of the proposed multi-agent framework for bounding-box fusion.
}
}
\label{fig:methodology}
\end{figure*}
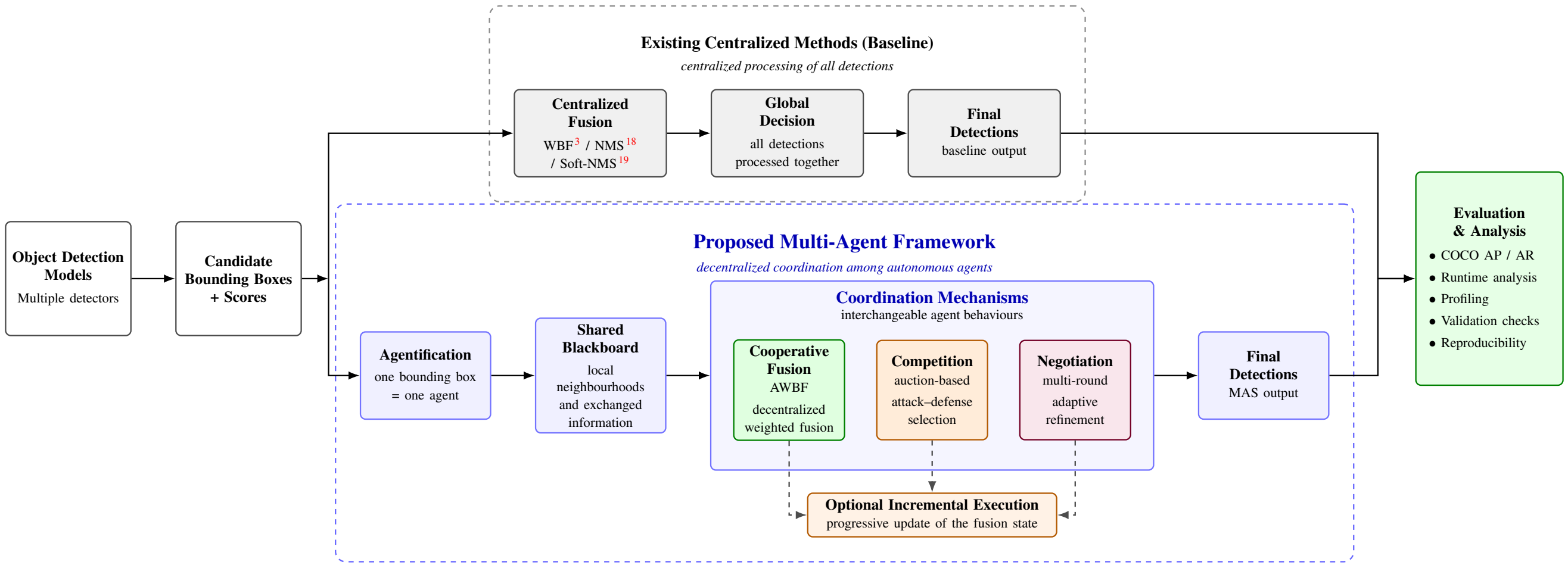

\blue{
Figure~\ref{fig:methodology} summarizes the proposed framework. 
Candidate detections produced by multiple object detectors can be processed either by existing centralized methods such as NMS, Soft-NMS and WBF, or by the proposed MAS framework. In the MAS branch, each bounding box is represented as an autonomous agent that exchanges information through a shared blackboard. Cooperative fusion, competition and negotiation are interchangeable coordination mechanisms. Incremental execution constitutes an optional execution model that progressively updates the fusion state independently of the selected coordination mechanism. Finally, all methods are evaluated under the same experimental pipeline to ensure fair comparisons.\\
The proposed framework separates the representation of detections from the coordination strategy used to process them. Consequently, different interaction mechanisms can be implemented while sharing the same agent representation, communication infrastructure, and evaluation pipeline. This modular organization allows cooperative, competitive and negotiation-based behaviours to be compared under identical experimental conditions.}
\color{blue}
\subsection{Agent Representation}

Within the proposed framework, each candidate bounding box is represented as an autonomous software agent. Rather than treating detections as passive geometric objects, the framework encapsulates each detection together with its associated information into an agent capable of communicating and interacting with neighbouring agents.

Each bounding-box agent maintains a local state composed of:
\begin{itemize}
    \item the bounding-box coordinates;
    \item the confidence score assigned by the detector;
    \item the originating detector (or model) identifier;
    \item optional detector reliability information;
    \item the set of neighbouring agents identified through spatial overlap.
\end{itemize}

Agent interactions are restricted to neighbouring detections belonging to the same object category. Neighbourhoods are constructed during an initial pre-clustering stage based on spatial overlap, allowing subsequent coordination mechanisms to operate independently within relatively small groups of candidate detections. This organization considerably reduces the number of pairwise interactions while preserving the local information required for decentralized decision making.

\color{black}

\subsection{Coordination Mechanisms}
\subsubsection{Decentralized Fusion (Agentified WBF)}
The first coordination mechanism supported by the proposed framework is cooperative fusion, whose objective is to reproduce the behaviour of the original Weighted Boxes Fusion (WBF) algorithm in a fully decentralized manner. Instead of relying on a central process to aggregate detections, neighbouring bounding-box agents collaboratively compute the fused detection using only locally exchanged information. This cooperative mechanism serves both as a validation of the proposed framework and as a baseline against which the alternative coordination strategies introduced later in this section are compared.

Each agent independently evaluates and refines object proposals using local confidence scores and predefined fusion criteria. The fusion process follows a probabilistic aggregation model, where an agent assigns weights to each bounding box based on spatial proximity, confidence score, and agreement with neighboring agents. Formally, given a set of bounding boxes \( B = \{b_1, b_2, ..., b_n\} \) with confidence scores \( S = \{s_1, s_2, ..., s_n\} \), the fused bounding box \( b_f \) is computed as:
$$
b_f = \sum_{i=1}^{n} w_i b_i, \quad \text{where } w_i = \frac{s_i}{\sum_{j=1}^{n} s_j}.
$$
This approach ensures that highly confident detections contribute more significantly to the final fused output while preserving the spatial consistency of object proposals.

\subsubsection{One-Shot Competition and Auction-Based coordination}
The second coordination mechanism supported by the proposed framework is auction-based competitive coordination. Unlike cooperative fusion, where neighbouring agents jointly contribute to a common solution, competitive coordination allows agents to compete for the ownership of overlapping detections. Each agent evaluates its neighbours through a utility function and independently determines whether its own proposal should be preserved, replaced, or fused with competing detections. The resulting behaviour generalizes the competitive attack--defense mechanism introduced in our previous work~\cite{daoud2024introducing} within a unified auction-based formulation.


Each agent proposes a bounding box and can attack competing agents to suppress their bounding boxes. In response, the targeted agent defends its bounding box with a counter-attack. The outcome is determined based on the relative attack and defense strengths, ensuring that only the most robust bounding boxes persist.

To quantify the interaction between two bounding boxes, we introduce the Intersection over Box area (IoB) metric, which assesses the relative spatial overlap between bounding boxes. Given two bounding boxes, $A$ and $B$, the IoB values are computed separately as:
\[
IoB_{A|B} = \frac{area(A \cap B)}{area(A)}, \quad IoB_{B|A} = \frac{area(A \cap B)}{area(B)}
\]
Unlike the widely used Intersection over Union (IoU) metric, which is defined as:
\[
IoU_{A,B} = \frac{area(A \cap B)}{area(A \cup B)}
\]
IoB is more suitable for our attack-defense mechanism. IoU treats both bounding boxes symmetrically, which does not align with the asymmetric nature of an attack (one agent challenging another). IoB, on the other hand, considers the relative dominance of one bounding box over the other, allowing for a more natural representation of how one agent's detection overlaps with and potentially suppresses another.

The attack strength of agent $A$ against agent $B$ and the defense strength of $B$ against $A$ are defined as follows:

\[
S_{\text{attack}}(A,B) = \text{confidence}_{A} \times IoB_{B|A}
\]
\[
S_{\text{defense}}(B,A) = \text{confidence}_{B} \times IoB_{A|B}
\]
Here, the confidence score of each bounding box represents the agent's certainty about its detection, while IoB modulates the strength based on spatial overlap.

The outcome of the interaction is decided based on the difference between attack and defense strengths, compared against a threshold $T$:
$$\text{Result}(A,B) = S_{\text{attack}}(A,B) - S_{\text{defense}}(B,A)$$
\textbf{winner determination:}
\[
\begin{cases}
\text{Result}(A,B) > T : & A  \text{ wins and }  B \text{ is removed}\\
\text{Result}(A,B) < -T : & B \text{ wins and } A \text{ is removed} \\
\text{otherwise}: & A \text{ and } B \text{ fuse using WBF}
\end{cases}
\]

\noindent The least case represent the area where agents can cooperate as their strengths are close. 
Threshold $T$ can determine the level of cooperativeness, and thus the value ($1 - T$) refers to the competitiveness level. ($T = 1$) indicates full cooperativeness settings, reverting to WBF. Contrarily, ($T = 0$) indicates full competitiveness unless attack and defense strengths are equal.

The attack--defense interaction can be interpreted as a decentralized first-price auction in which each agent submits a bid representing the quality of its detection. Rather than relying on a central auctioneer, neighbouring agents exchange their bids through the shared blackboard and independently determine the auction outcome using the common information available to all participants.
Each agent submits a bid \( b_i \) for its proposed bounding box based on a utility function \( U(b_i) \) that incorporates confidence, spatial overlap, and prior agent performance. Traditionally, the auctioneer (a designated agent) evaluates bids and selects the winner \( b_w \) in this kind of frameworks using a first-price auction model:
$$
b_w = \arg\max_{b_i} U(b_i),
$$
This competitive selection process enables dynamic prioritization of detections based on their relevance and trustworthiness, unifying attack-defense strategies under a formalized auction framework. 

Inspiring from our previous work~\cite{daoud2021ornina}, we can replace the central auctioneer role by a decentralized winner determination mechanism in which agents  auto-determine their winning or loosing of auction. This requires first the full information sharing, and second, that the agents are trustworthy and share the objective of enhancing the global performance of the system, this implies that no agent should have an interest in hiding information or making a false bid to maintain its box.

In this approach, each agent submits a \textbf{single bid} based on a computed \textbf{utility score} and $IoB$. This process consists of computing the utility scores, proposing bids for fusion based on merging criteria and an auto-determination of winner.

So when an agent $A$ wants to bid for taking over the bounding box of a neighbor agent $B$, $A$ calculates its utility function based on its bounding box confidence score, Intersection over Union (IoU) with competing bounding boxes, and model reliability:
    \[
    U_{A|B} = \alpha \times \text{confidence}_A + \beta \times \text{IoU}_{A,B} + \gamma \times \text{reliability}_A
    \]
    where $\text{confidence}_A$ is the confidence score associated with $A$'s bounding box, and $\text{reliability}_A$ is the reliability score assigned to the model that proposed $A$'s bounding box
Thus an agent $A$ can place a bid $Bid_{A|B}$ for tacking of the bounding box of an agent $B$ $$Bid_{A|B}=U_{A|B}\times \text{IoB}_{B|A}$$
\subsubsection{Auto-determination of Winner:} Relying on the shared information, each agent can determine whether its bid is the one with the highest value (thus it wins the auction) or not. 

To maintain the consistency with our previous approach, we retained the threshold $T$ as a parameter that control the level of cooperativeness. So that  If another bounding box has a close utility score (within $T$), the two boxes are merged using a confidence-weighted average like in classical WBF.
We can notice here that the main difference between this mechanism and the one based on defense and attack is that bids are weighted not only with confidence scores but alwo with other parameters such as $IoU$ and model reliability metrics that are also Incorporated within the utility function. 

\subsubsection{Adaptive Multi-Round Negotiation} 
The third coordination mechanism supported by the proposed framework is adaptive multi-round negotiation. Unlike cooperative fusion and one-shot competitive coordination, negotiation allows neighbouring agents to iteratively refine their proposals through repeated interactions before reaching a final decision. This mechanism introduces adaptability by allowing both the confidence scores and the bounding-box locations to evolve over successive negotiation rounds.
The negotiation follows a sequential updating process, where agents can raise their bids and adjust their bounding boxes in response to counter-offers from peers. Formally, at iteration \( t \), each agent updates its bounding box \( b_i^{(t)} \) using a weighted averaging function:
$$
b_i^{(t+1)} = \lambda b_i^{(t)} + (1 - \lambda) \bar{b}^{(t)},
$$
where \( \bar{b}^{(t)} \) is the mean proposal from neighboring agents, and \( \lambda \) is a rate controlling convergence speed. Negotiation continues until convergence criteria \( ||b_i^{(t+1)} - b_i^{(t)}|| < \epsilon \) are met. This iterative refinement allows agents to dynamically adapt to changing perception conditions, improving the overall quality of bounding-box fusion.

Beyond $T$, we introduce additional adaptability parameters that shape the negotiation process, allowing it to dynamically shift between fast, auction-like behaviors and gradual, consensus-driven refinement. These parameters include:

    Maximum Negotiation Rounds ($R_{max}$) governs the level of adeptness of agents by controlling  the number of iterations where agents adjust their confidence scores and bounding box positions.
    When $R_{max}=1$ the negotiation collapses into a one-shot, first-price auction, where the highest bid wins without further refinement, unless no clear winner is determined then fusion is applied.
    A higher $R_{max}$ value enables an iterative adjustment process, fostering adaptive negotiation where agents refine their bounding box positions over time.
    And to avoid uncontrolled increase in confidence, we introduce a cost for any compromise made by Bounding Box agent when modifying confidence scores. Agents have  Adjustment Weight $W$ defining how much an agent must move its bounding box when modifying confidence scores.
        When $W=0$, agents retain their original positions, creating static auction-style behavior.
        When $W\rightarrow1$, agents fully converge towards the strongest proposal, leading to an adaptive consensus-driven fusion process.
        
        \blue{Finally, the proposed framework supports an optional incremental execution model that is orthogonal to the coordination mechanisms presented above. Instead of postponing fusion until all interactions have been completed, the framework progressively updates a running fusion state as neighbouring agents exchange information. Consequently, incremental execution can be combined with any coordination strategy implemented within the framework, providing a memory-efficient alternative without modifying the underlying decision process.}

\section{Framework Architecture}

\begin{figure}[ht]
    \centering
    \includegraphics[width=\columnwidth]{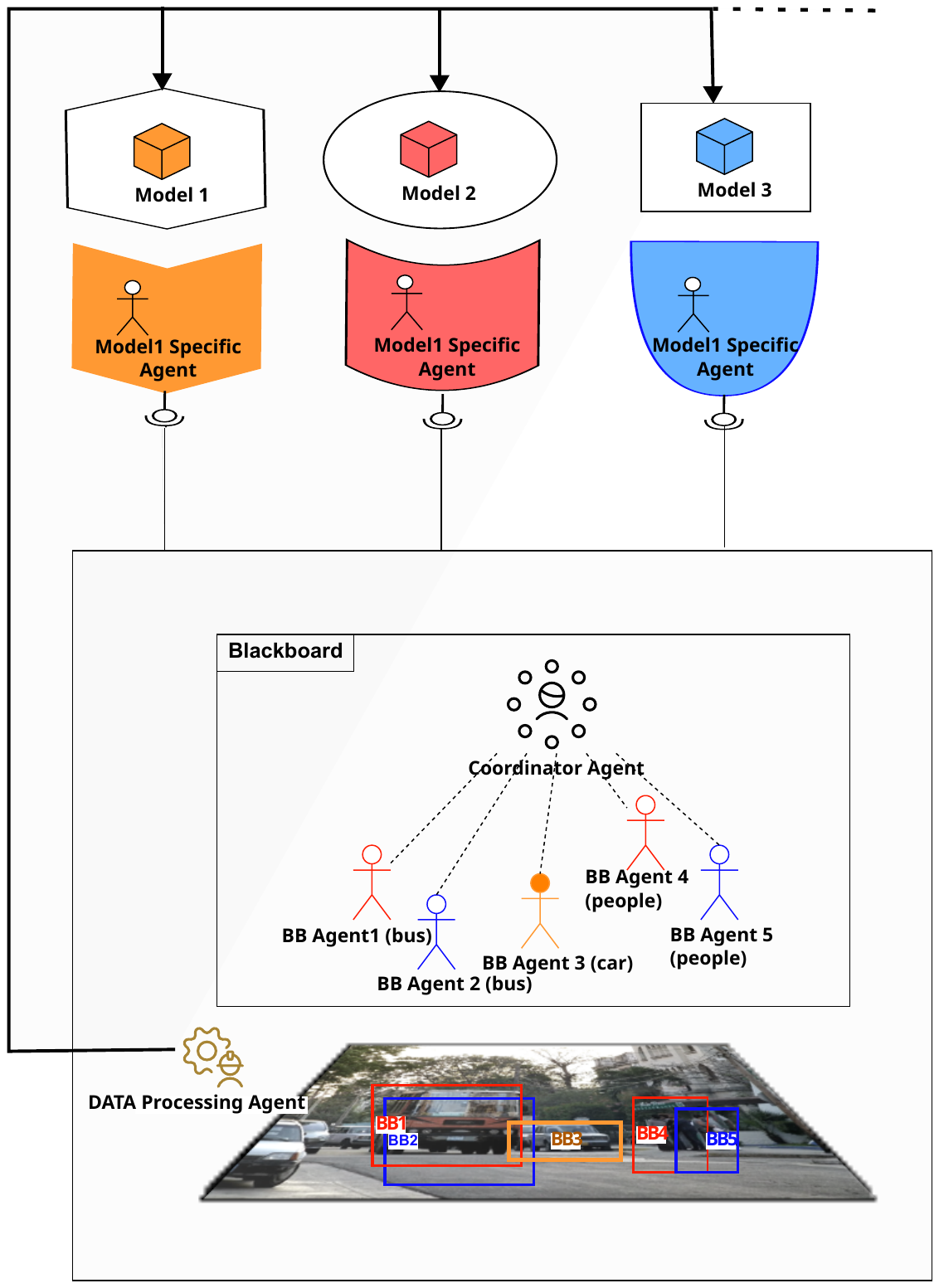}
    \caption{AWBF Agents, colors correspond to the models who generate initial bounding boxes}
    \label{fig:agents}
\end{figure}

The proposed framework follows a decentralized multi-agent architecture in which each candidate bounding box is represented by an autonomous software agent. Agents communicate through a shared blackboard that stores the current state of neighbouring detections, allowing different coordination mechanisms to be implemented independently of the underlying communication infrastructure. Figure~\ref{fig:agents} illustrates the main architectural components of the framework and their interactions.

Specific agent roles, from bounding box processing to model-specific adaptations, optimize performance and accuracy by leveraging domain-specific knowledge and algorithms~\cite{Wooldridge2009}.

\color{blue}
\subsection{Framework Components}

The proposed framework is centered around autonomous \emph{bounding-box agents}, which constitute the core entities responsible for decentralized coordination. 
\color{black}  These agents interact through a shared blackboard that provides a common communication and information-sharing mechanism. In addition to the bounding-box agents, the framework includes auxiliary agents that facilitate data integration and workflow management without directly participating in the coordination process.

\begin{itemize}

\item \textbf{Bounding-box Agents.} Each candidate detection is represented by an autonomous bounding-box agent that encapsulates its spatial coordinates, confidence score, detector identifier, and local interaction logic. These agents perform all decentralized coordination activities through the cooperative, competitive, or negotiation-based mechanisms presented in the previous section.

\item \textbf{Model-specific Agents (auxiliary).} Model-specific agents interface the framework with individual object detectors. They are responsible for importing detector outputs, converting them into the common internal representation, and optionally providing model-specific information such as detector reliability.

\item \textbf{Coordinator Agents (auxiliary).} Coordinator agents supervise the execution of the selected coordination mechanism, initialize the interaction process, and collect the final fused detections. They orchestrate the overall workflow but do not participate in the decentralized decision making performed by the bounding-box agents.

\end{itemize}

The interaction between agents is supported by a \textbf{shared blackboard}, which acts as the communication infrastructure of the framework. Rather than communicating directly, neighbouring bounding-box agents exchange information by reading and updating the blackboard~\cite{Nii1986}, which maintains the current state of candidate detections and intermediate coordination results. This communication model decouples the coordination mechanisms from the underlying implementation, allowing different agent behaviours to be incorporated within the same framework.
\color{black}

\subsection{Processing Workflow}

For any selected coordination mechanism, the workflow of AWBF involves the following steps:
\begin{enumerate}
\item \textbf{Data Input and Distribution:} Model-specific Agents extract bounding boxes from different models and transfer them to data processing agents who prepare and distribute bounding boxes to bounding box agents.
\item \textbf{Bounding Box Analysis and Posting:} Bounding box agents analyze and post findings to the blackboard, proposing fusions.
\item \textbf{Review and Fusion:} Coordinator agents review and finalize fusion decisions, consulting model-specific agents as needed.
\item \textbf{Final Processing and Output:} Data processing agents optimize the fused bounding boxes for downstream applications.
\item \textbf{Feedback and Adaptation:} The system adapts to changes by updating agent strategies or parameters based on performance metrics.
\end{enumerate}

\subsection{Bounding Box Agent Life-cycle}
\begin{figure}
    \centering
    \includegraphics[width=0.8\columnwidth]{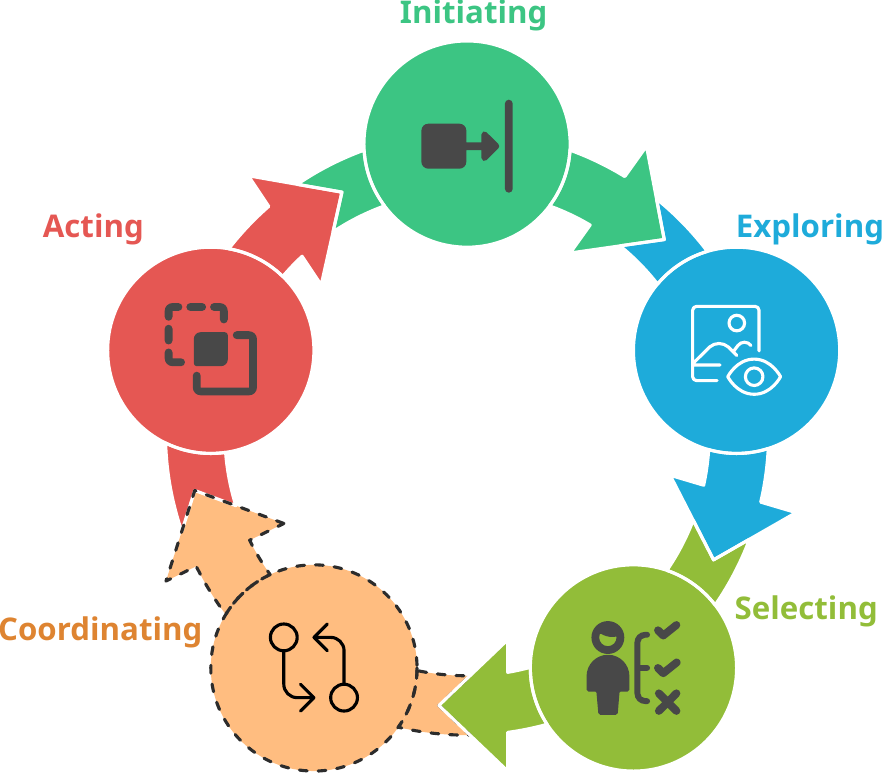}
    \caption{Bounding-box Agent Life-cycle}
    \label{fig:lifecycle}
\end{figure}

{
Regardless of the selected coordination mechanism, every bounding-box agent follows the same execution life-cycle (Figure~\ref{fig:lifecycle}). The life-cycle separates neighbourhood discovery, candidate evaluation, coordination, and decision execution into independent stages, allowing different interaction strategies to be incorporated without modifying the overall agent architecture.}

\begin{enumerate}
    \item \textbf{Initializing:} Each agent is instantiated with a bounding box proposal generated by an object detection model (e.g., YOLO~\cite{redmon2016yolo}, Faster R-CNN~\cite{RCNN}) and standardized by the corresponding model-specific agent, initiating attributes including spatial coordinates, confidence score, object category, and reliability factor associated with the model.
    
    \item \textbf{Exploring:} The agent queries the shared blackboard to gather contextual information, including overlapping bounding boxes, system constraints (e.g., IoU thresholds), and any relevant historical data that may influence decision-making
    . The exploration step represents a preliminary step to suggest a set of potential candidates.
    

    \item\textbf{Selecting:} Based on predefined selection criteria 
    , the agent evaluates potential interactions with other bounding boxes resulting from exploring its neighborhood. This evaluation includes overlap detection, confidence comparison, category consistency checks, and (if applicable) temporal coherence in tracking scenarios. This results in a final selection of fusion candidates.


    \item \textbf{Coordinating:} The agent engages in a coordination process that governs how it interacts with other agents in the system. This step is mechanism-dependent and can follow different strategies, we may have:
    \begin{itemize}
        \item Competition-based approaches, where the agent challenges conflicting bounding boxes and attempts to suppress weaker ones based on a predefined metric.
        \item Cooperation-based approaches, where the agent merges with others if agreement conditions (e.g., high IoU, similar confidence) are met.
        \item Or even one-to-many negotiations, agents iteratively adjust confidence scores and bounding box positions until a consensus is reached.
    \end{itemize}
    Since this step varies depending on the coordination mechanism, it is designed as a modular and configurable component that can be adapted to different applications.
    
    \item \textbf{Acting}: After coordination is resolved, the agent applies the final decision. This may involve fusing its bounding box with another, selecting the most reliable bounding box, or discarding redundant detections. The final bounding box result is then posted back to the blackboard for integration into the system.
    
    Instead of terminating, the agent returns to the initialization phase to process new detections or refine its results in continuous tracking scenarios, ensuring a dynamic and adaptable execution loop.
\end{enumerate}

This structured lifecycle allows for a seamless fusion of bounding boxes while maintaining adaptability across different coordination mechanisms. The design ensures that agents can dynamically switch between competition and cooperation, enabling robust decision-making in complex and dynamic environments.

\section{Technical Implementation}
Our implementation is developed in Python. The complete implementation and experimental framework are publicly available in the accompanying \href{https://github.com/anr-multitrans/AWBF}{GitHub repository\endnote{Source codes for AWBF is available on github :\\\url{https://github.com/anr-multitrans/AWBF}}}, utilizing the existing WBF codebase to maintain consistency in data processing. By forking the original WBF repository, we leverage developed libraries, utilities, and functions, ensuring the use of the exact same logic in data processing. This allowed us to focus on integrating MAS features without reinventing the core bounding box fusion logic. We built an ad-hoc MAS framework tailored to our requirements. The agents interact via a shared blackboard for communication, and the system supports both centralized and decentralized processing. Following the system architecture described in the previous section, one can implement diverse behaviors and a variety of solution method logics by only changing the decision logic of the bounding box agent and adjusting the coordination mechanism. 
Model-specific agents interact with existing object detection models to receive and process bounding boxes. These agents standardize detection outputs, converting them into a format that the MAS framework can process. This flexibility allows the system to support multiple vision models simultaneously, improving robustness and scalability.

Main implementation challenges included managing computation time, communication overhead, and integrating the MAS with existing computer vision models. 
By continuously refining the life-cycle of bounding box agents and expanding the available coordination strategies, our system aims to offer a flexible and intelligent approach to multi-agent perception in intelligent transportation systems.

\subsection{Implementation of Coordination Mechanisms}
Initially, and to explore the feasibility of agentifying WBF,  we developed two distinct agent behaviors; the decentralised cooperative WBF (Algorithm~\ref{algo:AWBF}) and the competitive behavor based on attack and defense forces (Algorithm~\ref{algo:AWBFc}). 
\begin{algorithm}
\caption{Decentralized WBF Algorithm (AWBF) - BoundingBox Agent behavior}
\begin{algorithmic}[1]
\State \textbf{Input:} Set of Bounding boxes $B$, confidence scores $S$, labels $L$
    \State Read $B$, $S$, $L$ from the blackboard
    \State Determine overlapping boxes as candidates for fusion
    \State Filter candidates using IoU metric
    \State Apply WBF on the final set of candidates
    \State Post fused boxes to the blackboard
\State \textbf{Output:} Fused bounding boxes
\end{algorithmic}
\label{algo:AWBF}
\end{algorithm}

\begin{algorithm}
\caption{Competitive Interaction Algorithm - BoundingBox Agent $A_i$ behavior}
\begin{algorithmic}[1]
\State \textbf{Input:} Set of Bounding-boxes $B$, confidence scores $S$, labels $L$
    \State $A_i$ reads overlapping boxes from the blackboard
    \For{each overlapping box $B_i$}
        \State Calculate $IoU$ and $IoB$ between $A_i$ and $B_j$
        \State Calculate $S_{\text{attack}} = \text{confidence}_{A_i} \times IoB_{B_j}$
        \State Calculate $S_{\text{defense}} = \text{confidence}_{B_j} \times IoB_{A_i}$
        \State Calculate result $R = S_{\text{attack}} - S_{\text{defense}}$
        \If{$R > T$}
            \State $A_i$ wins and $B_j$ is removed
        \ElsIf{$R < -T$}
            \State $B_j$ wins and $A_i$ is removed
        \Else
            \State Fuse $A_i$ and $B_j$ using weighted average
        \EndIf
    \EndFor
    \State $A_i$ posts result to the blackboard
\State \textbf{Output:} Final bounding boxes
\end{algorithmic}
\label{algo:AWBFc}
\end{algorithm}

\begin{figure}
    \centering
    \includegraphics[width=\columnwidth]{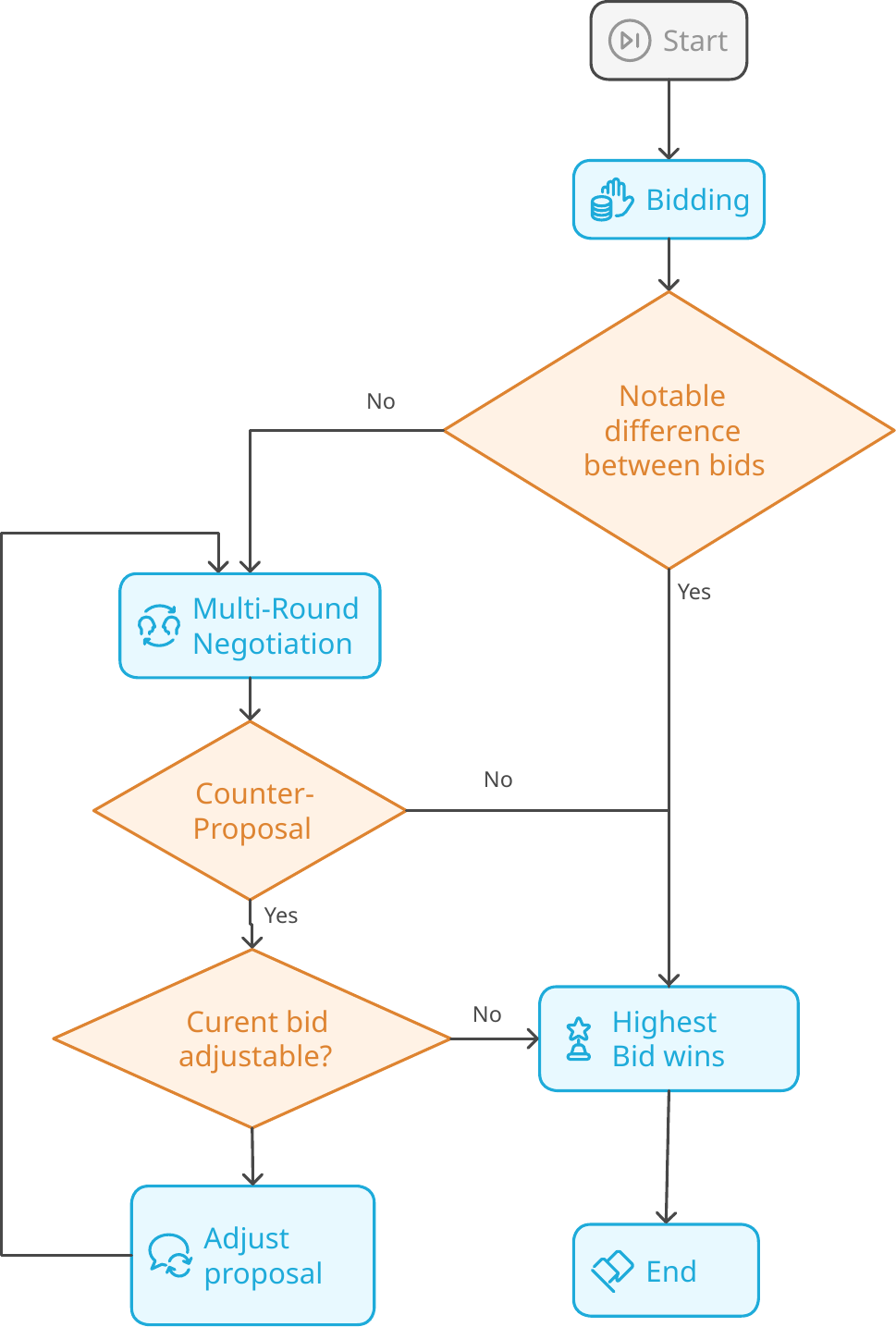}
    \caption{the AWBF multi-agent negotiation protocol}
    \label{fig:negotiation}
\end{figure}

\subsubsection{The Modular Implementation of the Negotiation}

~\\
The multi-round negotiation protocol follows a structured process, as represented in the flowchart in Figure~\ref{fig:negotiation}. Initially, each agent computes its utility score similarly to the simple bidding case. Following this, agents iteratively refine their proposals by adjusting both their confidence scores and bounding box coordinates over multiple negotiation rounds. If an agent seeks to increase its confidence score, it must shift its bounding box towards the leading proposal according to the equation:

$$B_{new}=(1-W).B_{old} + W.B_{competing}$$

where $W$ is a weight proportional to the confidence adjustment, computed as:
$$W=\frac{C'-C}{C'+C}$$

Conversely, if a bounding box is consistently outperformed, the agent either lowers its confidence or adjusts its position for better alignment. The agent continuously updates its utility score based on its revised bounding box position and confidence level. The negotiation process terminates when no agent significantly improves its bid or when the predefined maximum number of negotiation rounds is reached.

Our framework adapts dynamically using the following set of parameters:
\begin{itemize}
    \item $R_{max}$: Controls negotiation rounds; low values mimic auctions, high values enable iterative refinement.
    \item $W$: Adjusts bounding box shifts; $W=0$ keeps static positions (auction-like), $W\rightarrow1$ leads to full fusion.
    \item $T$: Governs fusion; low values enforce competition, high values encourage merging.
\end{itemize}

This flexibility ensures robustness across diverse object detection scenarios.

\section{Experimental Evaluation}
\blue{This section evaluates the proposed multi-agent framework through a progressive experimental protocol. The evaluation begins with an initial feasibility validation conducted on a random subset of the COCO validation dataset. The experiments are then extended to the complete COCO validation benchmark using a fully reconstructed evaluation pipeline, followed by dedicated analyses of the different coordination mechanisms, statistical stability, computational performance, and implementation characteristics.}

\subsection{Experimental Setup}
The proposed framework was evaluated using the MS COCO 2017 validation dataset, following the same detector ensemble and evaluation protocol adopted by the original Weighted Boxes Fusion (WBF) benchmark~\cite{solovyev2021weighted}. Unless otherwise stated, all experiments rely on the official COCO evaluation protocol implemented by the \texttt{pycocotools} API. The reported metrics correspond exactly to those produced by the official COCO evaluation software.
\begin{description}
\item[- Average Precision (AP)]: Reveals the model's ability to make accurate positive predictions by focusing on the model's ability to correctly predict positive instances among all retrieved instances.
\begin{itemize}
\item AP@[0.50:0.95]: mean Average Precision over ten IoU thresholds from 0.50 to 0.95.
\item AP@0.50: Average Precision computed at IoU threshold 0.50.
\item AP@0.75: Average Precision computed at IoU threshold 0.75.
\item AP$_S$: Average Precision for small objects.
\item AP$_M$: Average Precision for medium objects.
\item AP$_L$: Average Precision for large objects.
\end{itemize}
\item[- Average Recall (AR)]: Measuring the sensitivity by focusing on the model's ability to correctly identify positive samples from the entire pool of positive instances.
\begin{itemize}
\item AR$_1$: Average Recall with at most one detection retained per image.
\item AR$_{10}$: Average Recall with at most ten detections retained per image.
\item AR$_{100}$: Average Recall with at most one hundred detections retained per image.
\item AR$_S$: Average Recall for small objects.
\item AR$_M$: Average Recall for medium-sized objects.
\item AR$_L$: Average Recall for large objects.
\end{itemize}
\end{description}
Together, these metrics evaluate localization accuracy, robustness across object scales, and the ability of each fusion strategy to recover objects while controlling false positive detections.

\color{blue}
The detector ensemble consists of twenty-one heterogeneous object detectors spanning multiple architectures and performance levels. Using the same detector outputs throughout all experiments ensures that the comparison isolates the effect of the proposed coordination mechanisms from the object detection models themselves. Since the framework operates exclusively as a post-processing stage, no detector retraining or additional inference was performed.

\begin{table*}[ht]
 \caption{COCO evaluation metrics for the individual object detectors (first column) and the resulting fusion methods. 
    }
    \label{tab:benchmark}
    \centering
    \resizebox{\textwidth}{!}{\begin{tabular}{lccccccccccccc}
        \toprule
         & \multicolumn{6}{c}{Avg. Precision}& &\multicolumn{6}{c}{Avg. Recall} \\
         \cmidrule(lr){2-7} \cmidrule(lr){9-14}
        Detector & AP$_{[0.5 , 0.95]} $
        & AP$_{50}$ &
AP$_{75}$ &
AP$_S$ &
AP$_M$ &
AP$_L$ 
&~ ~ ~& 
AR$_1$ &
AR$_{10}$ &
AR$_{100}$ &
AR$_S$ &
AR$_M$ &
AR$_L$ \\
        \midrule
        EffNetB0 ~ ~ ~& 0.336 & 0.515 & 0.354 & 0.125 & 0.388 & 0.528 && 0.288 & 0.44 & 0.467 & 0.193 & 0.55 & 0.688 \\
        EffNetB0-m ~ ~ ~& 0.335 & 0.516 & 0.351 & 0.129 & 0.389 & 0.524 && 0.288 & 0.441 & 0.467 & 0.198 & 0.55 & 0.687 \\
        EffNetB1 ~ ~ ~& 0.392 & 0.581 & 0.418 & 0.186 & 0.447 & 0.571 && 0.322 & 0.501 & 0.532 & 0.294 & 0.599 & 0.735 \\
        EffNetB1-m ~ ~ ~& 0.392 & 0.581 & 0.417 & 0.184 & 0.447 & 0.571 && 0.323 & 0.502 & 0.531 & 0.279 & 0.602 & 0.735 \\
        EffNetB2 ~ ~ ~& 0.425 & 0.617 & 0.453 & 0.238 & 0.479 & 0.591 && 0.34 & 0.537 & 0.569 & 0.347 & 0.632 & 0.75 \\
        EffNetB2-m & 0.426 & 0.617 & 0.454 & 0.24 & 0.481 & 0.593 && 0.341 & 0.537 & 0.569 & 0.358 & 0.634 & 0.748 \\
        EffNetB3 & 0.459 & 0.65 & 0.491 & 0.28 & 0.503 & 0.616 && 0.359 & 0.569 & 0.604 & 0.404 & 0.654 & 0.77 \\
        EffNetB3-m & 0.455 & 0.646 & 0.487 & 0.282 & 0.494 & 0.618 && 0.357 & 0.566 & 0.6 & 0.412 & 0.65 & 0.766 \\
        EffNetB4 & 0.49 & 0.685 & 0.529 & 0.334 & 0.538 & 0.64 && 0.375 & 0.598 & 0.634 & 0.464 & 0.682 & 0.782 \\
        EffNetB4-m & 0.488 & 0.684 & 0.524 & 0.33 & 0.533 & 0.642 && 0.373 & 0.596 & 0.633 & 0.468 & 0.68 & 0.783 \\
        EffNetB5 & 0.505 & 0.7 & 0.544 & 0.343 & 0.549 & 0.646 && 0.383 & 0.619 & 0.656 & 0.5 & 0.698 & 0.791 \\
        EffNetB5-m & 0.502 & 0.696 & 0.539 & 0.335 & 0.546 & 0.645 && 0.379 & 0.614 & 0.651 & 0.484 & 0.692 & 0.789 \\
        EffNetB6 & 0.513 & 0.705 & 0.555 & 0.352 & 0.556 & 0.652 && 0.387 & 0.626 & 0.664 & 0.505 & 0.703 & 0.795 \\
        EffNetB6-m & 0.511 & 0.701 & 0.551 & 0.341 & 0.555 & 0.654 && 0.384 & 0.623 & 0.66 & 0.489 & 0.704 & 0.805 \\
        EffNetB7 & 0.521 & 0.71 & 0.562 & 0.37 & 0.562 & 0.66 && 0.39 & 0.633 & 0.671 & 0.517 & 0.711 & 0.801 \\
        EffNetB7-m & 0.519 & 0.71 & 0.558 & 0.364 & 0.562 & 0.659 && 0.388 & 0.63 & 0.668 & 0.509 & 0.71 & 0.803 \\
        DetRS & 0.515 & 0.71 & 0.654 & 0.318 & 0.565 & 0.676 && 0.384 & 0.628 & 0.671 & 0.479 & 0.723 & 0.828 \\
        DetRS-m & 0.515 & 0.707 & 0.564 & 0.316 & 0.563 & 0.677 && 0.384 & 0.629 & 0.673 & 0.486 & 0.721 & 0.834 \\
        resnet50& 0.496 & 0.697 & 0.538 & 0.299 & 0.543 & 0.656 && 0.378 & 0.607 & 0.64 & 0.457 & 0.686 & 0.8 \\
        resnet50-m& 0.496 & 0.694 & 0.535 & 0.296 & 0.545 & 0.657 && 0.379 & 0.61 & 0.642 & 0.464 & 0.689 & 0.799 \\
        yolo & 0.5 & 0.678 & 0.546 & 0.336 & 0.544 & 0.644 && 0.381 & 0.628 & 0.688 & 0.533 & 0.734 & 0.826 \\
        \midrule {Fusion method}&\multicolumn{13}{c}{Fusion results - Subset of 500 images - Competitive mode ($T=0$)}
        \\
        \midrule
        WBF & {0.673} & {0.894} & {0.709} & {0.605} & {0.731} & {0.846} && {0.471} & 0.627 & {0.846} & {0.8} & {0.85} & {0.867} \\
        AWBF & {{0.61}} & 0.66 & 0.625 & {{0.61}} & {{0.766}} & {0.675} && {0.395} & {{0.676}} & {0.745} & {0.664} & 0.706 & 0.819 \\
        AWBF-competitinon & {0.651} & 0.666 & 0.590    & 0.322 & {{0.636}} & {0.632} & &   {0.375}   & {{0.685}} & {0.764}  & {0.653}    & {0.743}  & {0.840}\\
         AWBF-Negotiation & {0.626} & 0.684 & 0.640    & {{0.622}} & {{0.780}} & {0.701} & &   {0.413}   & {{0.718}} & {0.778}  & {0.684}    & {0.741}  & {0.859}\\
         \midrule Fusion method&\multicolumn{13}{c}{Fusion results - Full benchmark - Adaptive mode ($T=0.5$)}\\
         \midrule

WBF
&
{0.489}
&
{0.673}
&
{0.538}
&
{0.349}
&
{0.536}
&
0.615
&
&
{0.376}
&
{0.639}
&
{0.708}
&
{0.584}
&
{0.746}
&
{0.834}
\\

AWBF
&
{0.489}
&
{0.673}
&
{0.538}
&
{0.349}
&
{0.536}
&
0.615
&
&
{0.376}
&
{0.639}
&
{0.708}
&
{0.584}
&
{0.746}
&
{0.834}
\\

AWBF-Competition
&
0.478
&
0.658
&
0.523
&
0.332
&
0.524
&
{0.627}
&&
0.376
&
0.628
&
0.696
&
0.569
&
0.735
&
0.826
\\
 AWBF Incremental
&
{0.489}
&
{0.673}
&
0.536
&
0.348
&
{0.536}
&
0.615
&&
{0.376}
&
{0.639}
&
{0.709}
&
{0.586}
&
{0.746}
&
{0.834}
\\
AWBF-Negotiation
&
0.468
&
0.663
&
0.509
&
0.320
&
0.517
&
0.606
&&
0.371
&
0.612
&
0.673
&
0.532
&
0.715
&
0.811
\\
        \bottomrule
    \end{tabular}
    }
   
\end{table*}

\subsection{Initial Validation}

Before conducting the complete benchmark evaluation, an initial validation was performed on a randomly selected subset of 500 images from the COCO validation dataset. The objective of this preliminary experiment was not to establish the final performance of the proposed framework, but rather to verify the feasibility of reformulating bounding-box fusion as a decentralized multi-agent coordination problem and to verify the correctness of the framework implementation and demonstrate the feasibility of decentralized bounding-box fusion.

The individual rows in Table~\ref{tab:benchmark} correspond to the object detectors used as inputs to the fusion process. Specifically, \emph{EffNetB0--B7} denote EfficientDet~\cite{tan2020efficientdet} models with EfficientNet-B0 to EfficientNet-B7 backbones, \emph{DetRS} refers to the Detection Transformer with Recursive Feature Pyramid architecture~\cite{carion2020end}, \emph{ResNet50} denotes the Faster R-CNN model~\cite{RCNN} with a ResNet-50 backbone~\cite{he2016deep}, and \emph{YOLO} denotes the You Only Look Once detector~\cite{redmon2016yolo}. Models with the suffix ``-m'' correspond to mirrored versions obtained through test-time augmentation.
\color{black}

The results show that the decentralized cooperative implementation reproduces comparable behaviour of classical WBF while enabling alternative coordination strategies through competition and negotiation. Although the competitive and negotiation-based mechanisms generally achieve slightly lower AP values than confidence-weighted fusion, they demonstrate that different decentralized coordination behaviours can be incorporated within the same framework without modifying the underlying agent architecture.

These preliminary experiments validate the feasibility of the proposed multi-agent formulation and provide the basis for the more comprehensive evaluation conducted on the complete COCO benchmark in the following subsection.

Notably, the results on this subset show that AWBF outperforms individual models whose outputs were used during the fusion process. Although our approach did not surpass the performance of the centralized WBF, it remained largely comparable. In particular, our method performed better than WBF on AP$_S$, AP$_M$, and AR$_{10}$\\

\begin{figure}[ht]
    \centering
    \includegraphics[width=\columnwidth]{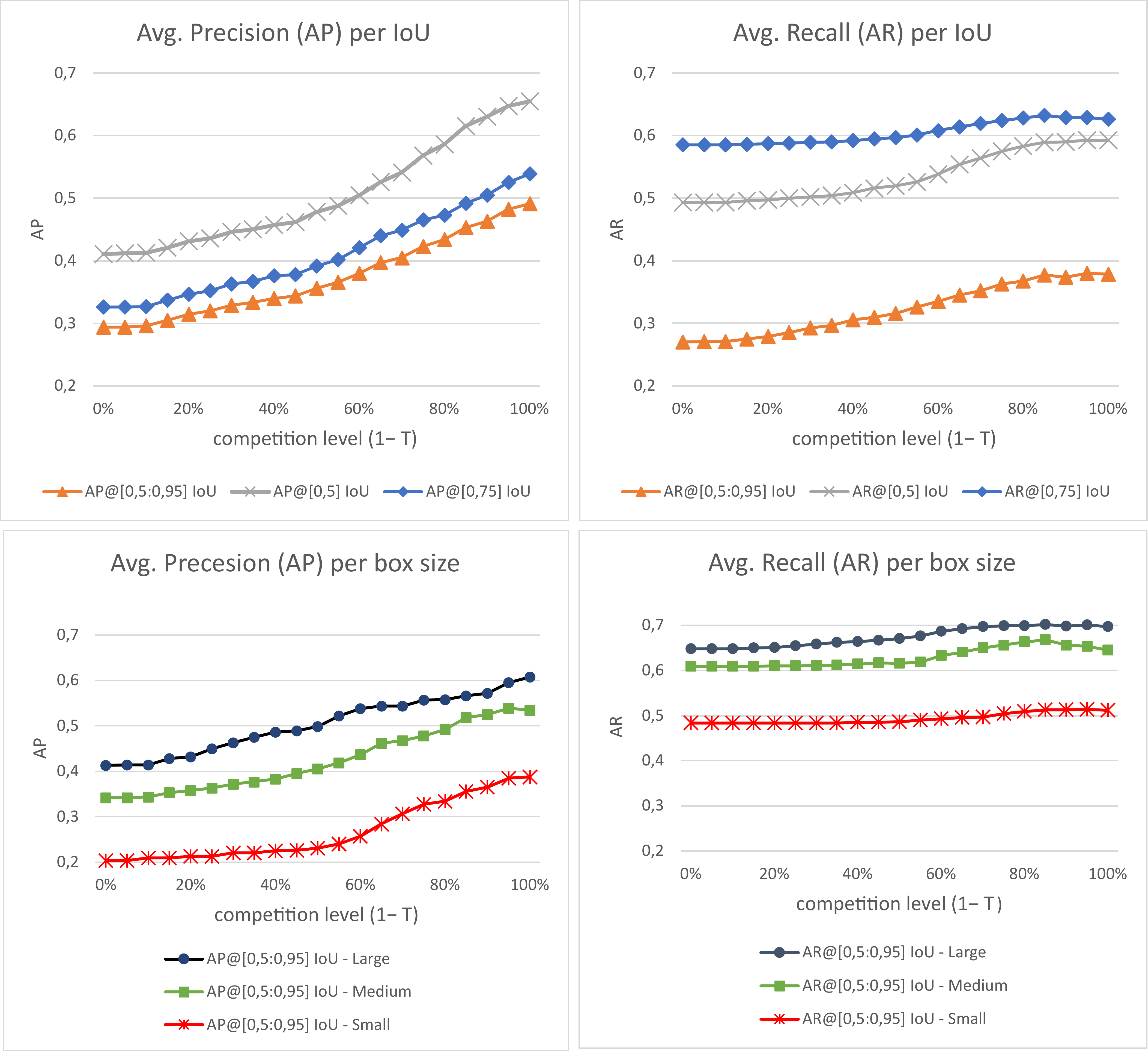}
    \caption{Evolution of COCO average precision (AP) and average recall (AR) metrics as the competition level ($1-T$) increases. A higher competition level corresponds to a lower cooperation threshold $T$, resulting in agents behaving more competitively during the fusion process.}
    \label{fig:coop-comp}
\end{figure}

The proposed framework allows the balance between competition and cooperation to be adjusted through the cooperation threshold $T$, where the competition level is defined as $(1-T)$. To study the effect of this parameter, we conducted multiple tests on the same subset of 500 images, while varying the competition level. As shown in Figure~\ref{fig:coop-comp}, increasing the competition level generally improved precision. This improvement is likely due to the competitive mechanism removing lower-scoring bounding boxes, thereby reducing false positives. Meanwhile, recall remained relatively stable, indicating that although fewer boxes were retained, sufficient accurate detections were preserved to maintain object coverage.

\begin{figure*}
    \centering
    \includegraphics[width=\textwidth]{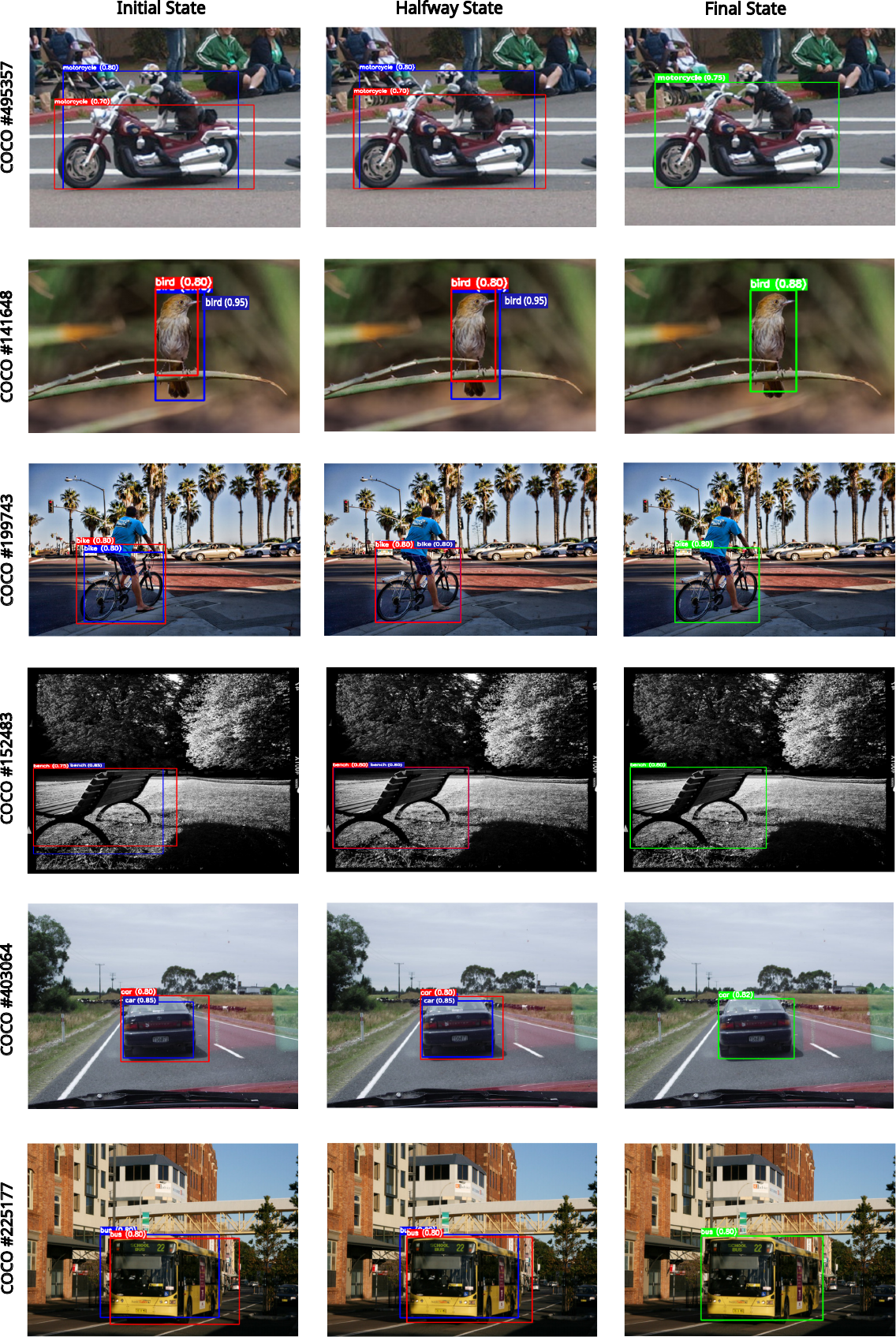}
    \caption{Evolution of bounding boxes, examples from COCO dataset}
    \label{fig:examples}
\end{figure*}

Figure~\ref{fig:examples} shows the adaptive approach's evolution of bounding boxes across three stages (initial, intermediate, final) for selected COCO images, highlighting direct fusion and intermediate adjustments.\\

\blue{
\subsection{Full Benchmark Evaluation}
Although the initial validation demonstrates the correctness and feasibility of the proposed framework, the limited dataset size does not provide a sufficiently representative assessment of overall detection performance. The following subsection therefore extends the evaluation to the complete COCO validation benchmark using the reconstructed experimental pipeline.
\\
The reproduced benchmark results are summarized in the bottom block of Table~\ref{tab:benchmark}. Overall, the reconstructed evaluation successfully reproduces the behaviour reported by the original WBF benchmark while extending it to all proposed multi-agent variants. As expected, the centralized WBF implementation achieves the highest overall detection accuracy. Nevertheless, the decentralized AWBF implementation reproduces exactly the same numerical performance, confirming that the decentralized execution preserves the mathematical behaviour of the original weighted fusion algorithm.
\\
The competition and negotiation mechanisms intentionally modify the decision process and therefore exhibit different precision--recall trade-offs. These mechanisms should therefore be interpreted as alternative coordination strategies rather than direct numerical replacements for WBF. 
\\The competitive coordination mechanism intentionally departs from classical weighted fusion. Instead of systematically merging overlapping detections, pairs of agents first compete through an auction-inspired attack--defense protocol based on confidence scores and asymmetric Intersection-over-Box (IoB) measures.
\\
The reproduced benchmark shows that this strategy decreases the overall Average Precision from $0.489$ to $0.478$. Similar reductions can be observed for AP$_{50}$ and AP$_{75}$. However, the decrease is relatively moderate considering that the underlying decision process is fundamentally different from weighted averaging.
\\
Interestingly, the competition mechanism achieves the highest AP$_L$ among all evaluated methods. Large objects generally receive multiple highly overlapping detections whose confidence scores differ significantly. In these situations, the competitive protocol tends to eliminate weaker detections while preserving the strongest localization, reducing localization ambiguity without significantly affecting object coverage.
\\
From an implementation perspective, this behaviour naturally follows from the pairwise competition algorithm. Each interaction compares only two neighbouring agents, allowing the stronger proposal to suppress the weaker one whenever the attack margin exceeds the cooperation threshold. As a result, redundant detections are progressively removed instead of being merged, producing a more selective final prediction set.
\\
Compared with pure competition, negotiation produces a more balanced behaviour. Although the overall AP decreases slightly further, the reduction is considerably smaller than would be expected from repeated coordinate modifications. The iterative exchanges enable neighbouring agents to gradually converge toward a common localization instead of immediately suppressing one another.
\\
Despite this fundamental difference in execution order, the reproduced benchmark demonstrates that Incremental AWBF produces virtually identical COCO metrics to both WBF and the original decentralized AWBF implementation. The small numerical differences observed for a few metrics remain within floating-point precision and originate exclusively from the order in which weighted sums are accumulated.
\\
\subsection{Computational Performance}
The proposed multi-agent framework introduces additional coordination mechanisms while maintaining computational performance comparable to classical bounding-box fusion methods. Since all approaches process the same detector outputs, the runtime differences arise exclusively from the interaction protocols between bounding-box agents.
All experiments were executed on a workstation equipped with an Intel\textsuperscript{\textregistered} Core\texttrademark\ Ultra~9~185H processor (16 cores, up to 5.1~GHz), 32~GB of RAM, a 1~TB NVMe SSD, and an NVIDIA RTX~2000 Ada Generation Laptop GPU with 8~GB of dedicated memory. The system was running a 64-bit operating system (see Table~\ref{tab:hardware}). Although the machine includes a dedicated GPU, all fusion algorithms and evaluation procedures were executed exclusively on the CPU, and no CUDA acceleration or GPU-specific optimizations were used. The GPU was therefore not involved in the reported runtime measurements. The reported execution times should be interpreted relative to this hardware configuration.
\begin{table}[ht]
\centering
\caption{Hardware configuration used for all experiments.}
\label{tab:hardware}
\resizebox{\columnwidth}{!}{
\begin{tabular}{ll}
\toprule
Processor & Intel Core Ultra 9 185H (16 cores) \\
Memory & 32 GB RAM \\
Storage & 1 TB NVMe SSD \\
GPU & NVIDIA RTX 2000 Ada Laptop (8 GB, unused) \\
Acceleration & CPU only (no CUDA) \\
Operating system & 64-bit Windows \\
\bottomrule
\end{tabular}}
\end{table}
\\
Table~\ref{tab:runtime} reports the execution time of each fusion strategy on the complete COCO benchmark.
From a theoretical perspective, a naïve interaction scheme would require $O(N^2)$ pairwise comparisons for $N$ detections. The proposed implementation avoids this behavior by first partitioning detections into independent clusters according to object class and IoU. Consequently, interactions are restricted to clusters of average size $k$, reducing the effective complexity to
\[
\sum_i O(k_i^2),
\]
where $k_i \ll N$ in practice. Since object detections are naturally sparse, this pre-clustering stage substantially improves scalability. Furthermore, the Incremental AWBF formulation maintains a running fusion state rather than storing all detections until a final reduction, yielding a linear $O(k)$ fusion step with constant additional memory for each cluster.
\begin{table}[ht]
\centering
\caption{Execution time of the evaluated fusion strategies.}
\label{tab:runtime}
\begin{tabular}{lc}
\toprule
Method & Runtime \\
\midrule
WBF & 6 min 19 s \\
AWBF & 7 min 09 s \\
AWBF-Competition & 7 min 46 s \\
Incremental AWBF & 8 min 47 s \\
AWBF-Negotiation & 31 min 54 s \\
\bottomrule
\end{tabular}
\end{table}
The decentralized AWBF implementation introduces only a limited overhead compared with the original WBF, demonstrating that the agentification process itself remains computationally efficient. Competition and Incremental AWBF incur a moderate additional cost due to pairwise interactions and incremental state updates, respectively. In contrast, the negotiation mechanism is significantly more expensive because agents iteratively exchange information and update their proposals over several negotiation rounds before convergence.
\\
To improve scalability, the implementation first partitions detections into independent clusters according to object class and IoU. Agent interactions are therefore restricted to small local groups, reducing the effective complexity from a global pairwise process to independent per-cluster computations. Furthermore, the incremental formulation maintains a running fusion state instead of storing all detections until the final reduction, requiring only constant additional memory during the fusion stage.
}

\begin{figure*}
    \centering
    \includegraphics[width=\textwidth]{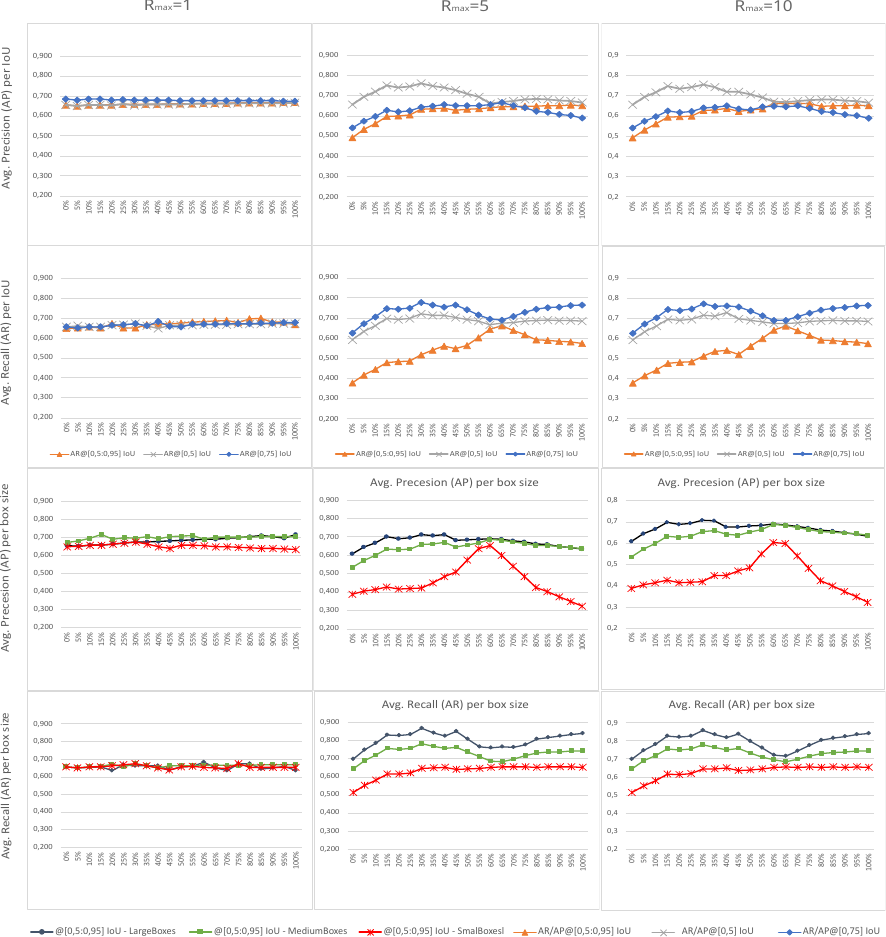}
    \caption{How the number of negotiation rounds (R) and the proposal adjustment weight (W) influence the final performance}
    \label{fig:RW}
\end{figure*}




\subsection{Adaptability Experiments} 
These experiments assess the modularity of the negotiation system by analyzing the impact of adjustment weight ($W$) and number of negotiation rounds ($R_{max}$) on performance. The results, presented in Figure~\ref{fig:RW}, highlight the potential of introducing diverse agent behaviors through parameter tuning.

The figure consists of a grid of curve diagrams, where rows represent different metric families (e.g., precision and recall across IoU thresholds or bounding box sizes), and columns correspond to three values of $R_{max}$ (1, 5, and 10). Each cell illustrates how the evolution of $W$ influences performance, with three curves per plot, each corresponding to an IoU range as defined in COCO metrics. The left and right extremes of the curves align closely with results from auction-based selection and fusion techniques, respectively, while the middle section captures the influence of $W$.

However, with $R_{max}=5 $ (second column), the system demonstrates noticeable improvements, showing that a limit of five negotiation rounds is sufficient for effective adaptation. Beyond this, further increasing $R_{max}$ to 10 rounds (third column) yields only eventual marginal gains, 
\blue{suggesting that most of the benefits of negotiation are achieved within the first few rounds.}

\blue{
Most performance curves tend to converge around $W \approx 0.7$. This indicates that, beyond this point, increasing the proposal adjustment weight has little influence on the final performance because agents have already reached a near-consensus regarding the fused bounding boxes. In other words, once the adjustment weight is sufficiently large, additional proposal modifications produce diminishing returns, suggesting that $W \approx 0.7$ provides a good trade-off between adaptability and convergence while avoiding unnecessary negotiation.
}

\color{blue}
\subsection{Coordination Mechanism Ablation Study}
Although our framework does not involve training or modifying object detection models, and therefore does not admit a classical deep-learning ablation study, we conduct an algorithmic ablation study to isolate the contribution of each coordination mechanism. Throughout all experiments, the predictions produced by the underlying object detectors remain unchanged, ensuring that every evaluated variant operates on exactly the same set of candidate detections. Consequently, any observed differences in the final COCO metrics originate exclusively from the fusion strategy itself rather than from the predictive capability of the detectors.
\\
The objective of this study is therefore to quantify the individual impact of the main components of the proposed multi-agent framework, namely: (i) the decentralized blackboard-based execution, (ii) the competition mechanism, (iii) the adaptive negotiation mechanism, and (iv) the incremental execution model. By progressively enabling these components while keeping the detector outputs fixed, the proposed ablation isolates the effect of each coordination strategy on the final detection performance.
\\
Table~\ref{tab:ablation} summarizes the effect of progressively introducing the main components of the proposed framework.
\begin{table*}[ht]
\centering
\caption{Ablation study isolating the effect of decentralization, competition, negotiation, and incremental state updates.}
\label{tab:ablation}
\resizebox{!}{!}{
\begin{tabular}{lcccccc}
\toprule
Configuration & Decentralized & Competition & Negotiation & Incremental & AP & AR$_{100}$ \\
\midrule
WBF baseline & No & No & No & No & 0.489 & 0.708 \\
AWBF & Yes & No & No & No & 0.489 & 0.708 \\
Incremental AWBF & Yes & No & No & Yes & 0.489 & 0.708 \\
AWBF-Competition & Yes & Yes & No & No & 0.478 & 0.696 \\
AWBF-Negotiation & Yes & No & Yes & No & 0.468 & 0.673 \\
AWBF-Compet-Inc. & Yes & Yes & No & Yes & 0.258 & 0.555 \\
AWBF-Nego-Inc. & Yes & No & Yes & Yes & 0.247 & 0.542 \\
\bottomrule
\end{tabular}
}

\end{table*}
The first ablation compares centralized WBF with AWBF. Both methods obtain identical AP and AR$_{100}$ values, confirming that the decentralized blackboard-based implementation reproduces the behaviour of WBF without degrading detection quality. This result supports the main feasibility claim of the paper: bounding-box fusion can be reformulated as a multi-agent coordination problem while preserving the behaviour of a strong centralized baseline.
\\
The second ablation introduces incremental execution. Incremental AWBF also matches WBF and AWBF, showing that updating the fusion state progressively does not alter the final weighted average when cluster membership remains fixed. This confirms that incremental execution changes the computational organization of the algorithm rather than the mathematical fusion rule.
\\
The third ablation introduces competition. AWBF-Competition reduces AP from 0.489 to 0.478 and AR$_{100}$ from 0.708 to 0.696. This decrease is expected because the attack--defense mechanism suppresses some detections before fusion. Competition therefore acts as a selectivity mechanism: it can reduce redundant detections, but may also remove valid hypotheses.
\\
The fourth ablation introduces negotiation. AWBF-Negotiation obtains AP = 0.468 and AR$_{100}$ = 0.673. This shows that, under the evaluated parameter setting, multi-round negotiation does not improve over WBF. However, it provides a distinct adaptive coordination mechanism that enables agents to refine proposals iteratively instead of making a single one-shot decision.
\\
Finally, the incremental-state variants following competition and negotiation produce substantially lower AP and AR$_{100}$ values. This indicates that forcing each post-interaction cluster into a single incremental representative is too aggressive for COCO evaluation, as it removes useful detection diversity. These variants are therefore treated as exploratory ablations rather than primary methods.
\\
Overall, the ablation study shows that the decentralized blackboard architecture and incremental execution preserve the WBF behaviour, while competition and negotiation introduce alternative coordination behaviours that trade accuracy for greater adaptability and interpretability.
\subsection{Statistical Stability Analysis}
Statistical validation of prediction methods is often performed using $k$-fold cross-validation, where a predictive model is repeatedly trained and evaluated on different partitions of the available dataset. This protocol provides an estimate of the model's generalization capability by accounting for variability introduced during the learning process.
\\
In contrast, the proposed framework does not involve detector training or parameter learning. Instead, it operates as a deterministic post-processing stage applied to fixed predictions generated by existing object detectors. Consequently, re-partitioning the dataset into training and validation folds would not alter the detector outputs nor the fusion process itself, making classical $k$-fold cross-validation inappropriate for assessing the stability of the proposed algorithms.
\\
For deterministic evaluation pipelines, image-level bootstrap resampling provides a more suitable alternative. Bootstrap analysis estimates the variability of the reported performance metrics by repeatedly sampling images with replacement from the evaluation dataset while keeping the underlying prediction files unchanged~\cite{tibshirani1993introduction}. The resulting distribution of the evaluation metrics allows estimating confidence intervals and paired comparisons between methods without introducing additional sources of variability.
\\
As a preliminary validation of the evaluation pipeline, we first performed a pilot experiment using ten bootstrap replicates composed of 500 randomly sampled images each. This initial experiment verified the correctness of the implementation and confirmed that the relative ranking of the different fusion methods remained consistent across independent image subsets.
\\
\begin{table}[t]
\caption{Pilot experiment results using ten  bootstrap replicates   composed   of   500   randomly   sampled   images each}
    \label{tab:bootstrap-10-500}
    \centering
    \resizebox{\columnwidth}{!}{
    \begin{tabular}{lrrrr}
\toprule
Method & AP mean & AP 95\% CI & $\Delta$AP vs WBF & $P(\Delta\mathrm{AP}>0)$ \\
\midrule
WBF & 0.5248 & [0.5073, 0.5388] & -- & -- \\
AWBF & 0.5248 & [0.5073, 0.5388] & 0.0000 & 0.000 \\
Incremental\_AWBF & 0.5248 & [0.5073, 0.5388] & 0.0000 & 0.000 \\
AWBF-competition & 0.5145 & [0.4916, 0.5278] & -0.0103 & 0.000 \\
AWBF-compet-Inc. & 0.2804 & [0.2648, 0.3007] & -0.2443 & 0.000 \\
AWBF-Negotiation & 0.5023 & [0.4832, 0.5208] & -0.0225 & 0.000 \\
AWBF-Nego-Inc. & 0.2667 & [0.2525, 0.2851] & -0.2580 & 0.000 \\
\bottomrule
\end{tabular}}
    
\end{table}
\\
\begin{table}[t]
\caption{Bootstrap stability analysis over 30 image-level bootstrap replicates of 1000 COCO validation images.}
\centering

\label{tab:bootstrap}
\resizebox{\columnwidth}{!}{\begin{tabular}{lrrrr}
\toprule
Method & AP (mean) & 95\% CI & $\Delta$AP vs WBF & $P(\Delta\mathrm{AP}>0)$\\
\midrule
WBF & 0.5129 & [0.4987, 0.5308] & -- & --\\
AWBF & 0.5129 & [0.4987, 0.5308] & 0.0000 & 0.000\\
Incremental AWBF & 0.5129 & [0.4987, 0.5308] & 0.0000 & 0.000\\
AWBF-Competition & 0.5021 & [0.4860, 0.5203] & -0.0108 & 0.000\\
AWBF-Negotiation & 0.4910 & [0.4759, 0.5146] & -0.0219 & 0.000\\
AWBF-Compet-Inc. & 0.2745 & [0.2595, 0.2880] & -0.2384 & 0.000\\
AWBF-Nego-Inc. & 0.2622 & [0.2479, 0.2799] & -0.2507 & 0.000\\
\bottomrule
\end{tabular}}

\end{table}
\\
For more robust statistical evaluation, we used thirty bootstrap replicates, each containing 1000 images sampled with replacement from the COCO validation set. This configuration provides sufficiently stable confidence interval estimates while remaining computationally tractable. Since the complete COCO validation set contains approximately 5000 images, using bootstrap samples equal to the entire dataset size would provide limited additional information while significantly increasing the computational cost.
\\
The bootstrap analysis confirms the conclusions obtained from the complete benchmark evaluation. The centralized WBF implementation, the decentralized AWBF implementation, and the proposed Incremental AWBF execution model produced statistically indistinguishable results. Across all bootstrap replicates, the paired differences between these three methods remained numerically zero (up to floating-point precision), confirming that the decentralized implementation exactly reproduces the mathematical behaviour of the original Weighted Boxes Fusion algorithm. Consequently, the observed equivalence is not limited to a single benchmark run but remains stable across independently resampled subsets of the validation dataset.
\\
In contrast, the competition-based and negotiation-based coordination mechanisms consistently exhibited lower Average Precision than WBF. These differences were also stable throughout the bootstrap analysis, confirming that they originate from the modified coordination strategy rather than from sampling variability. This behaviour is expected because these methods intentionally replace the confidence-weighted averaging performed by WBF with alternative decentralized decision mechanisms based on competitive interactions or iterative negotiations.
\\
The bootstrap evaluation also highlights the behaviour of the Incremental-State variants introduced in this work. Unlike Incremental AWBF, which preserves the exact weighted fusion result while modifying only the execution order, the Incremental-State variants progressively reduce the post-interaction detections into a single running cluster state. Their lower performance therefore reflects a different optimization objective rather than an implementation deficiency. These variants should consequently be interpreted as exploratory decentralized execution models whose purpose is to investigate alternative state-propagation strategies rather than to maximize COCO detection metrics.
\\
Overall, the bootstrap analysis provides additional evidence supporting the reproducibility and robustness of the proposed framework. More importantly, it confirms that the principal contribution of this work is not an incremental improvement of the numerical detection metrics, but rather the introduction and validation of a modular multi-agent framework capable of reproducing the behaviour of centralized fusion algorithms while enabling the systematic investigation of decentralized coordination mechanisms such as cooperation, competition, auction-based selection, adaptive negotiation, and incremental execution models.

\color{black}



\section{Discussion and Conclusions}
Our results demonstrate that a multi-agent decentralized coordination framework can achieve bounding box fusion performance comparable to centralized WBF while offering increased flexibility through tunable negotiation mechanisms.
WBF already does a good job across all metrics, leaving little room for improvement with alternative approaches. However, we can notice some improvement with negotiation-based AWBF, particularly for small and medium objects and recall at IoU 0.5, as they help refine detections and avoid over-filtering. Although competition-based AWBF performs worse on small objects due to its suppression mechanism, it still maintains comparable results in other cases.

The system’s adaptability is primarily influenced by the cooperation threshold ($T$), the adjustment weight ($W$), and the number of negotiation rounds ($R_{max}$), each playing a distinct role in shaping agent interactions and decision-making.

The cooperation threshold ($T$) governs the balance between competition and cooperation. Lower values enforce a stricter selection process, favoring only the strongest bounding boxes and reducing false positives, whereas higher values promote merging, leading to more inclusive fusion. The adjustment weight ($W$) determines how much an agent modifies its bounding box when adjusting confidence scores. A low $W$ keeps agent proposals rigid, maintaining a competitive stance, while a higher $W$ allows more adaptability, enabling agents to refine their positions over multiple iterations. The number of negotiation rounds ($R_{max}$) defines how much adaptation occurs. When limited to a single round, the system behaves like a first-price auction with no further adjustments. Increasing $R_{max}$ allows progressive refinement, shifting from competitive selection to a more adaptive fusion process. However, our experiments indicate that beyond five rounds, additional iterations provide little benefit, and in some cases, early fusion leads to better results, particularly for small object precision and recall on larger objects.

These findings highlight that adaptability is crucial in optimizing performance. The optimal range for $W$ ($[0.15, 0.4]$) suggests that maintaining a degree of competitiveness while allowing controlled adaptation is beneficial. Additionally, an interesting phenomenon occurs around $W=0.7$, where different performance metrics converge, as if the system naturally balances precision and recall rather than prioritizing one over the other. This effect was not explicitly designed but deserves further investigation to better understand the emergent behavior.

This work introduces a modular multi-agent coordination framework for bounding box fusion, demonstrating that adaptive negotiation mechanisms can serve as a viable decentralized alternative to traditional centralized fusion methods. The ability to transition dynamically between auction-based competition and cooperative consensus offers a flexible and scalable approach to object detection.
Further analysis is needed to refine the relationship between negotiation parameters and performance, particularly regarding the observed balance between precision and recall at specific values of WW. A deeper investigation into how these mechanisms behave across different datasets and object categories would help validate the adaptability of the approach in diverse settings. Additionally, developing methods to automatically adjust parameters based on detection conditions could further enhance the system’s robustness. 

Our approach, like NMS and WBF, is both model-agnostic and context-semi-agnostic, as it combines bounding boxes solely based on confidence scores and intersection ratios. This design choice makes the fusion process lightweight and efficient, as it does not require complex feature extraction or deep integration with specific model architectures. However, this simplicity comes at the cost of not leveraging semantic information or contextual plausibility, which can lead to high-confidence false positives — particularly when overlapping bounding boxes correspond to different objects or when multiple instances of the same class are clustered together. Since the fusion relies purely on geometric alignment and confidence weighting, it may struggle with ambiguous or complex scenes. Exploring the integration of geometric criteria with contextual reasoning could help reduce false positives and enhance robustness.
To improve computational efficiency, we can explore technical solutions such as CUDA-based parallel processing on GPUs, which align with the decentralized and inherently parallel nature of multi-agent systems (MAS). This would ensure that the framework remains scalable and suitable for real-time and resource-constrained scenarios.

\begin{acks}
This work is funded in part by the French National Research Agency as part of the MultiTrans project under reference ANR-21-CE23-0032.
\end{acks}
\theendnotes
\bibliographystyle{SageV}
\bibliography{att_1}

\end{document}